\documentclass[10pt,twocolumn,letterpaper]{article}

\usepackage[pagenumbers]{cvpr} 

\definecolor{cvprblue}{rgb}{0.21,0.49,0.74}
\usepackage[pagebackref,breaklinks,colorlinks,allcolors=cvprblue]{hyperref}

\def\confName{CVPR}
\def\confYear{2027}

\usepackage{algorithm}
\usepackage{algpseudocode}
\usepackage{capt-of}
\usepackage{multirow}
\usepackage{colortbl}
\definecolor{oursbg}{RGB}{243,240,255}
\newcommand{\method}{\texttt{HotSwap}\xspace}
\newcommand{\methodflash}{\texttt{HotSwap-Flash}\xspace}
\newcommand{\methodultra}{\texttt{HotSwap-UltraFlash}\xspace}
\newcommand{\bench}{\texttt{HotSwapBench}\xspace}

\newcommand{\maskop}{\operatorname{Locate}}
\newcommand{\cleanop}{\operatorname{CleanForward}}
\newcommand{\para}[1]{\par\noindent\textbf{#1}\ }

\title{Hot-Swapping On-Screen Content in Streaming Video Generation}

\author{Hengyuan Cao\textsuperscript{1} \quad Mingyu Qi\textsuperscript{2} \quad
Mingxuan Liu\textsuperscript{1} \quad Yunhong Lu\textsuperscript{1} \quad Min Zhang\textsuperscript{1}\\
\textsuperscript{1}Zhejiang University \qquad \textsuperscript{2}Fudan University
}

\begin{document}
\twocolumn[{%
\renewcommand\twocolumn[1][]{#1}%
\maketitle
\vspace{-3em}
\begin{center}
    \includegraphics[width=\textwidth]{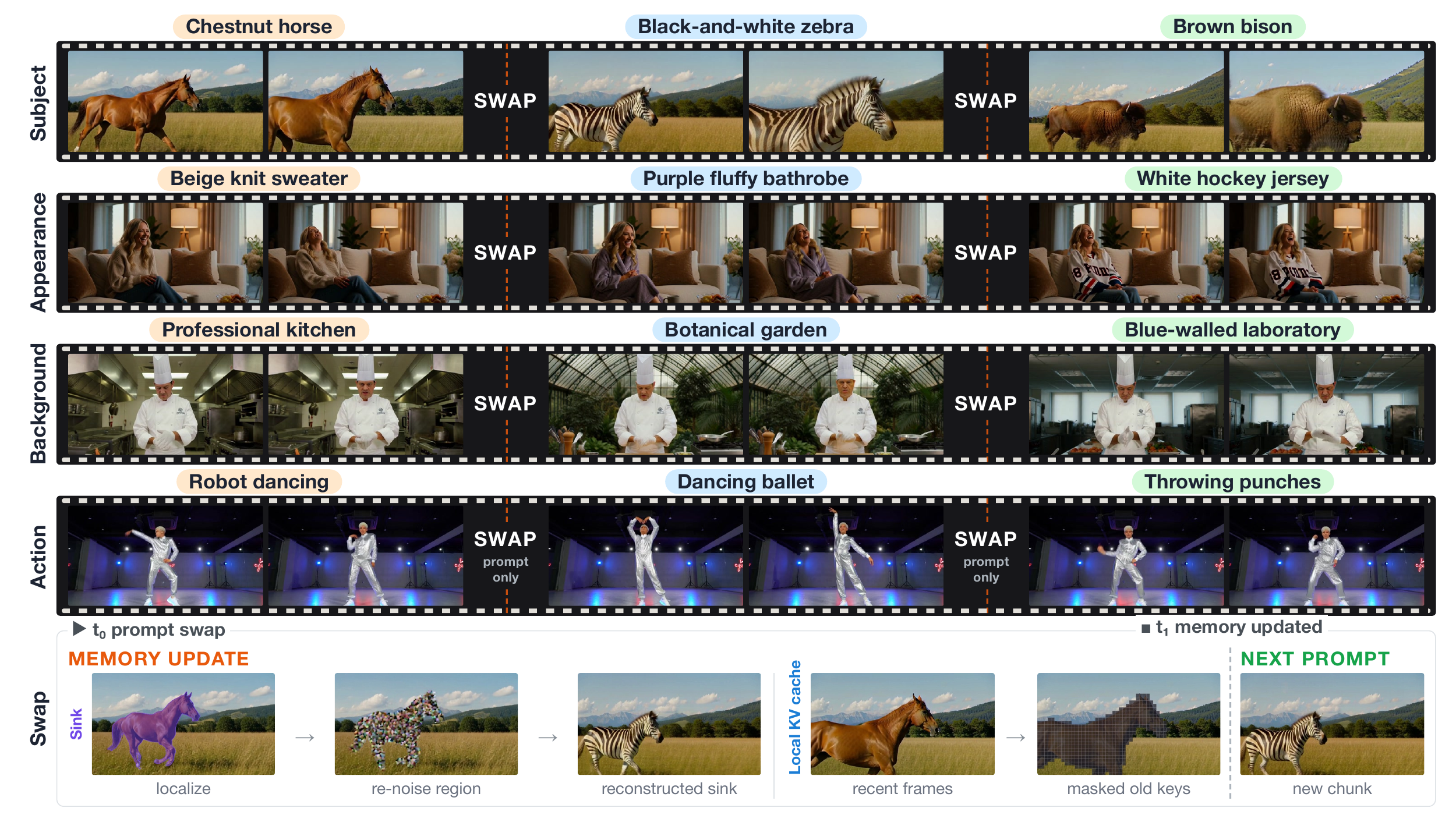}
    \captionof{figure}{\textbf{Hot-swapping on-screen content with \method.}
    Each strip is one stream under three successive prompts. Subject, appearance, and background swaps replace on-screen content while the stream continues; action swaps only change the prompt.
    \textbf{Bottom:} at a swap, \method localizes the old content, regenerates that region of the anchor, and masks the matching local KV.}
    \label{fig:teaser}
\end{center}
\vspace{1em}
}]
\begin{abstract}
Streaming video generation promises interactive applications such as swapping a game character or changing the scene, which require abrupt prompt switches that replace on-screen content while the ongoing motion continues.
Existing prompt-switching methods mainly target gradual transitions; under an abrupt switch, the cached visual history keeps reproducing the old content.
The old content persists in two parts of the visual memory: a persistent sink that serves as the long-term anchor of the stream, and a local KV cache that carries recent frames.
We present \method, a training-free pipeline that updates the sink and the local cache together at each switch.
First, \emph{Regional Anchor Reconstruction} grounds the content named by the changed text and regenerates only these regions of the anchor with the frozen generator.
Second, \emph{Selective History Masking} hides the same content in recent frames from attention, so it no longer competes with the reconstructed anchor, while the rest of the history carries the motion forward.
Third, \emph{Temporal Anchor Tethering} keeps the anchor at a fixed temporal distance from the current frames, which would otherwise grow with the stream under native rotary encoding.
Together, these operations realize the requested change while preserving unedited content and ongoing motion.
On \bench, a prompt-switching benchmark that we construct, \method nearly doubles the text--video directional alignment (CLIP-Dir) of the strongest prior method (0.21 \vs 0.11), while matching the best VBench quality among prior methods.
\end{abstract}
    
\section{Introduction}
\label{sec:intro}

\begin{figure}[t]
    \centering
    \includegraphics[width=\linewidth]{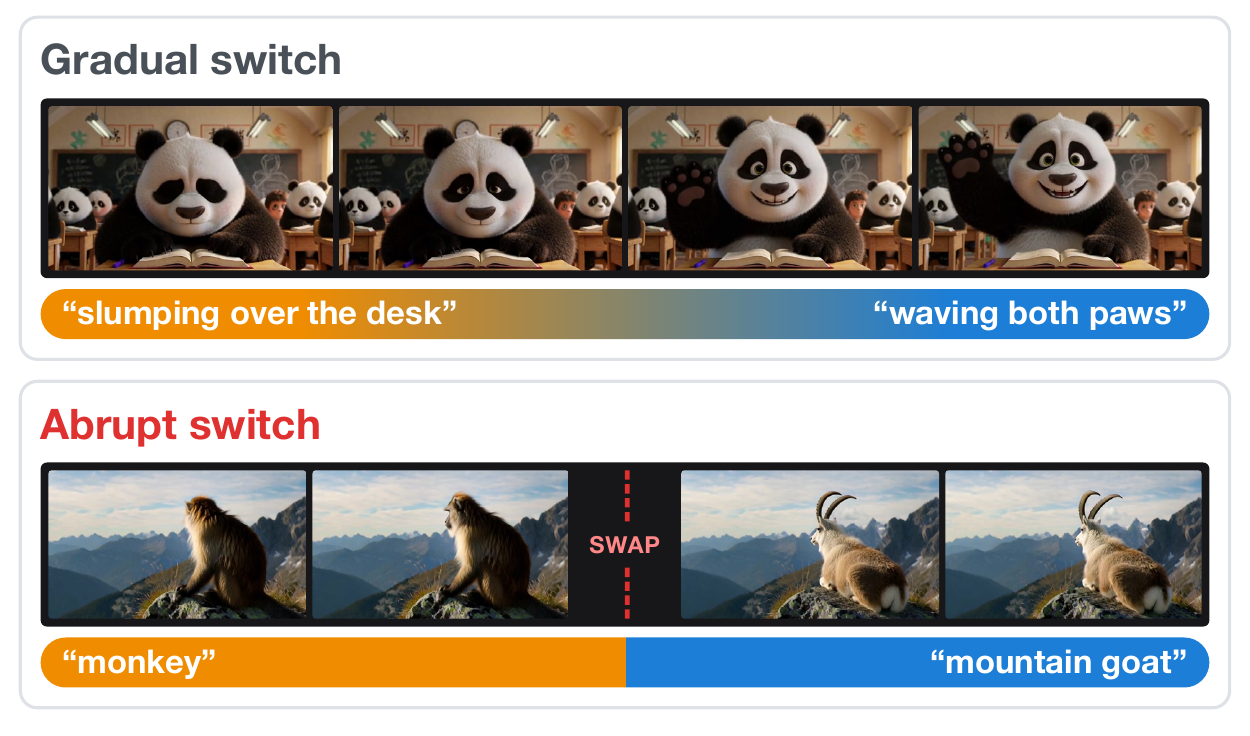}
    \caption{\textbf{Gradual \vs abrupt prompt switches.}
    \textbf{Top:} in a gradual switch, the new prompt unfolds from the established scene over time.
    \textbf{Bottom:} in an abrupt switch, as in character or scene swaps, on-screen content must be replaced at once.}
    \label{fig:switch_types}
\end{figure}

Video generation is moving from fixed clips toward streams that users can steer as they unfold.
Few-step autoregressive models combine causal generation with key--value (KV) caching to produce new frames without recomputing the full video history~\citep{yin2025slowbidirectionalfastautoregressive,huang2025selfforcingbridgingtraintest,zhu2026causalforcingautoregressivediffusion,yang2025longliverealtimeinteractivelong}, and related efforts extend video models toward interactive control and world simulation~\citep{shin2026motionstreamrealtimevideogeneration,feng2026streamdiffusionv2streamingdynamicinteractive,zhang2026vidus2realtimeinteractive,huang2026solarwmopendatascalable,huang2026longwamscalingcontextworldaction}.
This progress promises interactive applications in which a user changes the prompt in the middle of a stream: swapping the character in a game, or changing the scene while the character keeps walking.
Such applications require \emph{hot-swapping} on-screen content: an \emph{abrupt prompt switch} replaces content already on screen at once, while the stream keeps running and the ongoing motion and the unedited parts of the scene continue (\cref{fig:switch_types}, bottom).

Abrupt switches conflict with the visual memory of a streaming generator.
The cached history that keeps the stream coherent also encodes the content the user asks to replace.
Existing prompt-switching methods mainly target \emph{gradual} transitions (\cref{fig:switch_types}, top), in which new events unfold from the established scene: they recache history under the new prompt~\citep{yang2025longliverealtimeinteractivelong,yang2026anchorforcinganchormemory}, retrieve or inject prompt-relevant memory~\citep{ji2025memflowflowingadaptivememory,tan2026swiftpromptadaptivememoryefficient}, decay and flush the cache for scene transitions~\citep{wu2026echoforcingscenememoryframework,yesiltepe2026infinityropeactioncontrollableinfinitevideo}, or plan intermediate states between the old and new prompts~\citep{rao2026cornerscutstategroundedtransitions}.
Under an abrupt switch, the retained history keeps reproducing the old content, whereas clearing it discards the evidence for the rest of the scene and the ongoing motion.
Abrupt switching thus calls for a selective memory update, which remains largely unexplored.

We start from attention sinks.
In streaming language and video models, early tokens kept visible throughout generation stabilize long rollouts and anchor scene content~\citep{xiao2024efficientstreaminglanguagemodels,yang2025longliverealtimeinteractivelong,yi2025deepforcingtrainingfreelong,ye2026dysinkdynamicframesinks,li2026rollingsinkbridginglimitedhorizon,yu2026disenforcingdisentanglingsemanticanchoring}.
This makes a persistent sink a natural anchor for a switch: if the anchor is revised, every subsequent frame attends to the revised content.
Two obstacles remain.
First, recent history still encodes the old content and competes with the revised anchor.
Second, under native rotary position encoding, the anchor recedes from the frames being generated as the stream grows, which weakens its influence long after the switch.

We present \method, a training-free pipeline that maintains a persistent anchor in a streaming generator, writes each switch into it, and adapts the rest of the visual memory accordingly (\cref{fig:teaser}).
\emph{Regional Anchor Reconstruction} grounds the content named by the changed text with open-vocabulary detection and video segmentation, then regenerates only these regions of the anchor with the frozen generator and refreshes its cached states.
\emph{Selective History Masking} excludes the keys of the same content in recent frames from attention, so the old content no longer competes with the reconstructed anchor, while the rest of the history carries the motion forward.
\emph{Temporal Anchor Tethering} re-indexes the temporal positions read by attention so that the anchor stays at a fixed distance from the current frames, however long the stream runs.
Content-preserving switches, such as a new action, keep the visual memory and only change the text condition.
A hot swap should not stall the stream, yet decoding the cached frames and segmenting the old content through them dominates the cost of a switch.
We therefore provide two accelerated variants, \methodflash and \methodultra, that localize on a few keyframes and broadcast the masks over time, leaving the memory update itself unchanged.
All pretrained weights stay frozen, and the same update applies to Self Forcing, Causal Forcing, and TaoMate-H3~\citep{huang2025selfforcingbridgingtraintest,zhu2026causalforcingautoregressivediffusion,taomate2026}.

To evaluate this setting, we construct \bench by rewriting VBench prompts and their extended descriptions into structured prompt sequences~\citep{huang2023vbenchcomprehensivebenchmarksuite,huang2024vbenchcomprehensiveversatilebenchmark}.
Each sequence changes exactly one slot per switch, covering subject, appearance, background, action, and mixed updates; the action group serves as a continuation control.
On \bench, \method nearly doubles the directional CLIP similarity of the strongest prior method (0.21 \vs 0.11), while matching the best VBench quality among prior methods.
\methodultra prepares a switch in the time needed to generate 13 frames on Wan-based generators (0.8\,s at 16\,fps) and 43 frames on H3 (1.8\,s at 24\,fps), with CLIP-Dir within 0.007 of \method on all three backbones; once the old history is evicted, generation returns to within 3\% of its pre-switch speed.

Our contributions are:
\begin{itemize}
    \item To our knowledge, we are the first to systematically study abrupt prompt switching in streaming video generation, where on-screen content must be replaced while unedited content and ongoing motion are preserved.
    \item We propose \method, a training-free pipeline that revises the visual memory of a frozen streaming generator by chaining regional anchor reconstruction, selective history masking, and temporal anchor tethering, together with keyframe-based variants that shorten switch preparation to the time of generating 13--43 frames.
    \item We construct \bench, a structured prompt-switching benchmark, and show that \method substantially improves switch response over prior methods across streaming backbones without sacrificing visual quality.
\end{itemize}

\section{Related Work}
\label{sec:related}

\subsection{Streaming Video Generation}
Autoregressive diffusion generates frames or chunks conditioned on earlier outputs, and Diffusion Forcing~\citep{chen2024diffusionforcingnexttokenprediction} connects next-token prediction with sequence diffusion through independent per-token noise levels.
Few-step causal generators are obtained by distilling a bidirectional teacher~\citep{yin2025slowbidirectionalfastautoregressive}, training through autoregressive rollouts~\citep{huang2025selfforcingbridgingtraintest}, initializing from an autoregressive teacher~\citep{zhu2026causalforcingautoregressivediffusion}, or adding reward-weighted distillation~\citep{lu2025rewardforcingefficientstreaming}.
LongLive~\citep{yang2025longliverealtimeinteractivelong} builds on Wan~\citep{wan2025wanopenadvancedlargescale} with a frame sink and prompt-conditioned KV recaching, and follow-up work scales its infrastructure, distillation, and context~\citep{chen2026longlive20nvfp4parallelinfrastructure,yang2026longliveplugonceforalldistillationvideo,huang2026longwamscalingcontextworldaction}.
TaoMate~\citep{taomate2026} adapts MiniMax H3~\citep{minimaxh3} to audio--video streaming, and RAVEN and SolarWM~\citep{lu2026ravenrealtimeautoregressivevideo,huang2026solarwmopendatascalable} span Wan, LTX, and H3.
Interactive systems further add motion control, real-time pipelines, authoring interfaces, and evaluation~\citep{shin2026motionstreamrealtimevideogeneration,feng2026streamdiffusionv2streamingdynamicinteractive,zhang2026vidus2realtimeinteractive,li2026streamstudioexploringvideoauthoring,streamevalteam2026streamevalevaluatinginteractivestreaming}.
Frame sinks stabilize long rollouts and have been made dynamic or rolling~\citep{ye2026dysinkdynamicframesinks,li2026rollingsinkbridginglimitedhorizon}; Disen-Forcing~\citep{yu2026disenforcingdisentanglingsemanticanchoring} traces this stability to a sparse set of attention heads, and Recast the Past~\citep{ma2026recastpaststablelong} keeps the full context instead.
These works treat the sink as a fixed reference; we revise its content at a switch.

\subsection{Online Prompt Control and Visual Revision}
Prompt switching in streaming generators is handled mainly through the cached visual history.
LongLive and Anchor Forcing recache history under the new prompt~\citep{yang2025longliverealtimeinteractivelong,yang2026anchorforcinganchormemory}, Grounded Forcing blends old and refreshed caches by temporal proximity~\citep{chen2026groundedforcingbridgingtimeindependent}, MemFlow and SWIFT retrieve or inject prompt-relevant memory~\citep{ji2025memflowflowingadaptivememory,tan2026swiftpromptadaptivememoryefficient}, and Infinity-RoPE and Echo-Forcing flush the cache or decay it by old--new key discrepancy for cuts and scene transitions~\citep{yesiltepe2026infinityropeactioncontrollableinfinitevideo,wu2026echoforcingscenememoryframework}.
SEGUE~\citep{rao2026cornerscutstategroundedtransitions} instead inserts planned intermediate prompts so that a switch passes through plausible transition states.
These methods favor gradual transitions, whereas we replace on-screen content at once by regionally reconstructing the anchor and masking the matching recent keys.

Visual changes can also come from denoising guidance~\citep{lo2025promptprogressiontamingvideo} or editing models.
Streaming editors~\citep{jiao2026streamedittrainingfreevideoediting,wang2026liveeditrealtimediffusionbasedstreaming,zhao2026sanastreamingrealtimestreamingvideo,xiao2026joyaivideoeditrealtimeopenendedvideo,hu2026streamingvideoeditingeasy,margaryan2026aredittrainingfreeautoregressivevideo} edit an existing source video, and EditStream and InfinityEdit~\citep{zhou2026editstreamunifiedautoregressiveframework,tong2026infinityeditinfinitevideoediting} train models to carry edits into future frames.
An image editor followed by video continuation is another route, but its latency adds editing, codec processing, and cache initialization.
In contrast, \method revises content within the running generator, without training or a separate editing pass.

\section{Method}
\label{sec:method}

\begin{figure*}[t]
    \centering
    \includegraphics[width=\textwidth]{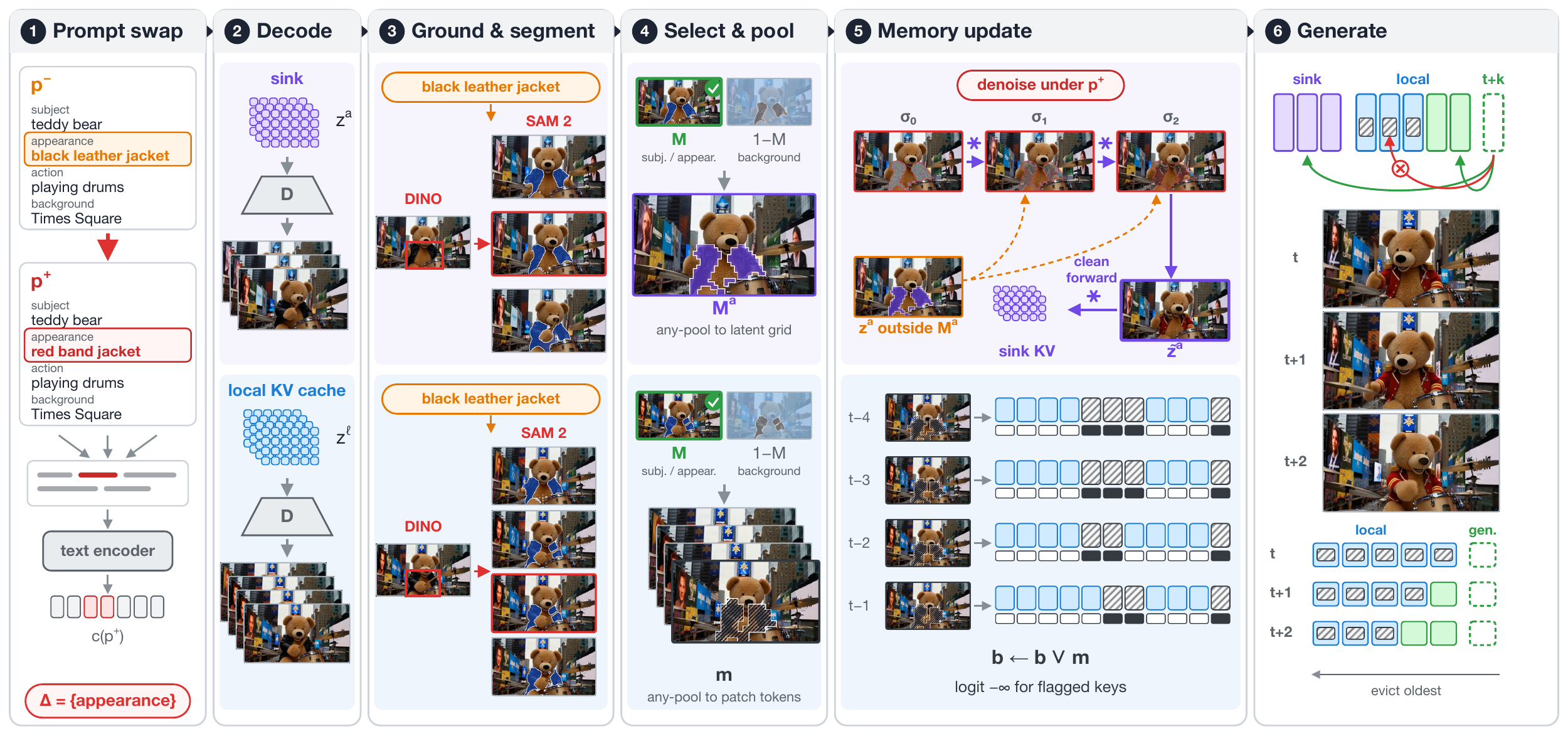}
    \caption{\textbf{Pipeline of \method on a real stream} (appearance swap).
    Stages \textcircled{\scriptsize 1}--\textcircled{\scriptsize 6} are described in \cref{sec:swap,sec:locate,sec:anchor,sec:history}; the upper and lower lanes process the sink and the local KV cache.
    Intermediate denoising states in \textcircled{\scriptsize 5} are illustrative.}
    \label{fig:pipeline}
\end{figure*}

An abrupt prompt switch must replace on-screen content while the stream keeps running.
After introducing the streaming cache (\cref{sec:prelim}), we follow the stages of \cref{fig:pipeline}: the prompt swap (\cref{sec:swap}, \textcircled{\scriptsize 1}), localization of the old content (\cref{sec:locate}, \textcircled{\scriptsize 2}--\textcircled{\scriptsize 4}), the memory update of the sink and the local cache (\cref{sec:anchor,sec:history}, \textcircled{\scriptsize 5}), and generation under the new prompt (\cref{sec:history}, \textcircled{\scriptsize 6}).
Temporal Anchor Tethering (\cref{sec:rope}) and the accelerated variants (\cref{sec:flash}) refine how the stream reads the sink and how fast the switch is prepared.
The complete algorithm is in Algorithm~\ref{alg:update} (\cref{sec:supp_algorithm}).

\subsection{Preliminaries}
\label{sec:prelim}

\para{Streaming generation.}
Let $z_n$ denote the $n$-th latent chunk of the stream.
A frozen few-step denoiser $F_\theta$ generates $z_n$ from noise, conditioned on a text prompt $p_n$ and the cached visual history $\mathcal C_n$.
After denoising, a clean forward pass commits the KV states of $z_n$ to the cache, and a rolling window bounds the recent history.
Wan-based systems use a video diffusion transformer and video VAE~\citep{wan2025wanopenadvancedlargescale}; H3 represents video and audio in a packed multimodal sequence~\citep{minimaxh3}.
All pretrained weights and the native sampler of each backbone stay unchanged.

\para{Sink and local KV cache.}
\citet{xiao2024efficientstreaminglanguagemodels} observe that early tokens in streaming language models receive high attention and that retaining them stabilizes inference.
Streaming video methods likewise keep early frames visible throughout generation as frame sinks~\citep{yang2025longliverealtimeinteractivelong,yi2025deepforcingtrainingfreelong}.
We split the cache into a persistent sink $\mathcal C^a$ and a local KV cache $\mathcal C^\ell$.
The sink is derived from a saved clean latent $z^a$; since every later frame attends to it, it serves as the long-term anchor of the stream, and we refer to its content as the anchor.
The local cache holds the most recent frames within a rolling window and carries the ongoing motion forward.
At an abrupt switch, both parts still encode the old content, so \method updates them together.

\subsection{Prompt Swap}
\label{sec:swap}

Each prompt is a structured description with separate slots for the subject, its appearance, the action, and the background, among other scene attributes that stay fixed in our study (\cref{fig:pipeline}, \textcircled{\scriptsize 1}).
The slots are rendered into one full description for the text encoder.
For consecutive prompts $p^-$ and $p^+$, let $\Delta$ be the set of changed slots.
A change of subject, appearance, or background replaces on-screen content and triggers the stages below.
A change of action only continues the ongoing event: we keep the visual cache unchanged and use $p^+$ directly for generation.
For each saved latent $z^r$ in the sink or the local cache, we also keep the prompt slots $p^r$ under which it was generated.

\subsection{Localizing the Old Content}
\label{sec:locate}

\para{Decode.}
We decode the saved sink latent $z^a$ and the local chunks in the window with the native VAE (\cref{fig:pipeline}, \textcircled{\scriptsize 2}).

\para{Ground and segment.}
For each decoded reference, the old content named by $\Delta$ in its own slots $p^r$ serves as the text query (\cref{fig:pipeline}, \textcircled{\scriptsize 3}).
Grounding DINO~\citep{liu2024groundingdinomarryingdino} selects the highest-scoring box on the middle frame, and SAM~2~\citep{ravi2024sam2segmentimages} produces a mask and tracks it across frames.

\para{Select and pool.}
A subject or appearance switch keeps the object mask $M$, whereas a background switch uses the complement $1-M$ of the retained subject mask (\cref{fig:pipeline}, \textcircled{\scriptsize 4}).
The selected pixel masks are any-pooled to the latent grid of the sink, giving the binary anchor mask $M^a$, and to the patch tokens of each local chunk, giving a token mask $m_j$ for every old local key $j$.

\subsection{Regional Anchor Reconstruction}
\label{sec:anchor}

The first half of the memory update regenerates the masked region of the anchor under $p^+$ (\cref{fig:pipeline}, \textcircled{\scriptsize 5}, top), following the spatial blending principle of Blended Diffusion~\citep{Avrahami_2022} with the native streaming sampler.
Let $1\geq\sigma_0>\cdots>\sigma_K=0$ be the reconstruction noise schedule.
We initialize the entire anchor at the first noise level:
\begin{equation}
    \widetilde z_{\sigma_0}
    =(1-\sigma_0)z^a+\sigma_0\epsilon_0.
    \label{eq:initial}
\end{equation}
At each step, the frozen model proposes
$\widehat z_{\sigma_{k+1}}$ under the new condition $p^+$.
We then restore the unselected region to a reference at the same noise level:
\begin{align}
    r_{\sigma_{k+1}}&=(1-\sigma_{k+1})z^a
        +\sigma_{k+1}\epsilon_{k+1}, \label{eq:reference}\\
    \widetilde z_{\sigma_{k+1}}&=
        M^a\odot\widehat z_{\sigma_{k+1}}
        +(1-M^a)\odot r_{\sigma_{k+1}}.
    \label{eq:clamp}
\end{align}
The final reference $\widetilde z^a=\widetilde z_{\sigma_K}$ therefore equals $z^a$ outside $M^a$ in latent space.

Once reconstruction finishes, a single clean forward pass on $\widetilde z^a$ under $p^+$ refreshes the sink cache:
\begin{equation}
    \widetilde{\mathcal C}^a
    =\cleanop_\theta(\widetilde z^a,p^+).
    \label{eq:refresh}
\end{equation}
The resulting KV states replace the entire sink cache, including the unedited positions outside $M^a$, because their keys and values in deeper layers also depend, through cross-token attention, on the edited region and on $p^+$.

\subsection{Selective History Masking}
\label{sec:history}

The second half of the memory update hides the old content in the local KV cache (\cref{fig:pipeline}, \textcircled{\scriptsize 5}, bottom).
Let $b_j\in\{0,1\}$ be a persistent exclusion flag for each old local key $j$, initialized to $0$ when the key is committed to the cache.
Across successive prompt switches, we accumulate the token masks of \cref{sec:locate} by token identity:
\begin{equation}
    b_j\leftarrow b_j\lor m_j.
    \label{eq:accumulate}
\end{equation}
The attention logits become
\begin{equation}
    \ell_{ij}=
    \begin{cases}
        q_i^\top k_j/\sqrt d,& b_j=0,\\
        -\infty,& b_j=1,
    \end{cases}
    \label{eq:attention}
\end{equation}
under the native causal and window constraints.
An excluded key thus receives zero softmax mass and no longer influences generation, while the remaining local keys and the anchor stay visible at their original positions.

\para{Generation.}
After the update, the next chunks are generated under $p^+$ from the refreshed sink and the unmasked local keys (\cref{fig:pipeline}, \textcircled{\scriptsize 6}).
New clean commits are visible, and each masked key leaves with the rolling window.

\subsection{Temporal Anchor Tethering}
\label{sec:rope}

\begin{figure}[t]
    \centering
    \includegraphics[width=\linewidth]{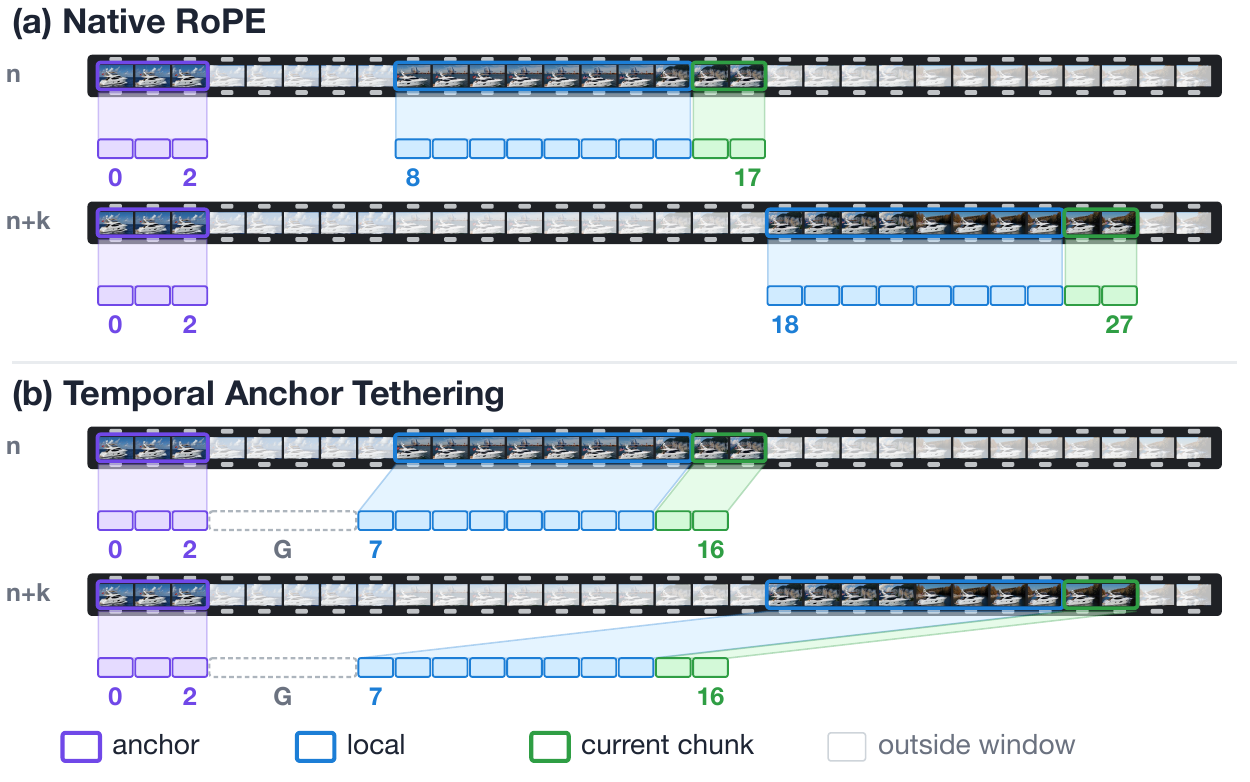}
    \caption{\textbf{Temporal Anchor Tethering.}
    (a) Native RoPE indices let the anchor drift away from the current chunk.
    (b) Tethering keeps the anchor at a fixed temporal distance.}
    \label{fig:rope}
    \vspace{-1.5em}
\end{figure}

The reconstructed anchor only helps if later frames keep attending to it throughout the stream.
Streaming generators apply rotary position embedding (RoPE) with absolute latent indices before keys enter the cache.
The anchor stays at the very first indices, whereas the latents of the $n$-th chunk sit at indices that grow with $n$.
Their temporal distance therefore grows without bound as the stream continues, so the reconstructed anchor becomes ever more remote from the new frames that should follow it.
Moreover, these growing indices eventually exceed the temporal range seen during pretraining, and the resulting positional extrapolation gradually degrades visual quality.
Temporal Anchor Tethering keeps this distance fixed and all coordinates within the training range for the whole stream (\cref{fig:rope}), which also reduces quality drift over long streams (\cref{sec:supp_other_metric}).

\para{Position-free cache.}
We cache keys \emph{before} rotation and apply RoPE only when attention reads them.
This makes position assignment independent of when a key was computed; the reconstructed anchor is cached once and rotated with the same coordinates as the original anchor.

\para{Four-segment temporal coordinates.}
At each attention read, the visible keys consist of $S$ anchor latents, $L$ local latents, and the $C$ latents of the current chunk.
We assign them virtual temporal coordinates
\begin{equation}
    \tau=\big[\,0,\dots,S-1,\;\;\underbrace{S+G,\dots,S+G+L+C-1}_{\text{local and current chunk}}\,\big],
    \label{eq:rope}
\end{equation}
which place the anchor first, followed by a virtual gap of $G$ empty positions, and then the local history and current chunk as one contiguous segment (\cref{fig:rope}b).
Queries of the current chunk use the last $C$ coordinates.
Only the temporal RoPE phases are replaced; the spatial phases remain native.
The current chunk thus starts $G+L+1$ positions after the last anchor latent, however long the stream runs.

The coordinates of Eq.~\eqref{eq:rope} take effect once more than $S+G+L$ latents have been generated.
Before that, every read uses each token's native absolute index, so the opening of the stream follows the base model's native positions.

\subsection{Accelerated Variants}
\label{sec:flash}
A hot swap should not stall the stream, yet decoding (\textcircled{\scriptsize 2}) and segmenting (\textcircled{\scriptsize 3}) every latent of the anchor and the local cache dominate the switch cost (\cref{sec:latency}).
Because the anchor and the local cache cover only a few seconds, the old content moves little within them.
We therefore introduce two accelerated variants that localize on a few keyframes and broadcast the resulting masks over time.
Each selected latent is decoded on its own, and Grounding DINO and SAM~2 run on its last decoded RGB frame only, so SAM~2 no longer tracks the mask across frames.
The single-frame mask is any-pooled to the latent grid as before and copied to the latent positions it represents.
\methodflash keeps one keyframe per temporal unit of the anchor and of each local chunk.
\methodultra goes further and uses exactly two keyframes: one for the whole anchor and the most recent latent of the local window for the whole local cache.
Both variants change only stages \textcircled{\scriptsize 2}--\textcircled{\scriptsize 3}; stages \textcircled{\scriptsize 4}--\textcircled{\scriptsize 6} are identical to \method.

\begin{table}[t]
    \centering
    \caption{\textbf{Composition of \bench.}}
    \label{tab:benchmark}
    \begin{tabular}{@{}llr@{}}
        \toprule
        Group & Requested update & Sequences\\
        \midrule
        Subject & Replace the subject & 30\\
        Appearance & Change an attribute & 30\\
        Background & Replace the setting & 30\\
        Action & Specify the next action & 30\\
        Mixed & Interleave update types & 30\\
        \bottomrule
    \end{tabular}
\end{table}

\begin{table*}[t]
\centering
\caption{\textbf{Quantitative results on Wan-based generators.}}
\label{tab:wan}
\setlength{\tabcolsep}{3.6pt}
\renewcommand{\arraystretch}{1.08}
\resizebox{\textwidth}{!}{%
\begin{tabular}{@{}l *{2}{c} *{2}{c} *{6}{c}@{}}
\toprule
\multirow{2}{*}{Method} & \multicolumn{2}{c}{Text alignment} & \multicolumn{2}{c}{Edit locality} & \multicolumn{6}{c}{Video quality (VBench)} \\
\cmidrule(lr){2-3}\cmidrule(lr){4-5}\cmidrule(l){6-11}
 & CLIP-Align$\uparrow$ & CLIP-Dir$\uparrow$ & $\Delta$CLIP-I$\uparrow$ & $\Delta$DINO$\uparrow$ & Subj.$\uparrow$ & Back.$\uparrow$ & Smooth.$\uparrow$ & Aesth.$\uparrow$ & Imag.$\uparrow$ & Quality$\uparrow$ \\
\midrule
\multicolumn{11}{l}{\textit{Prior methods}} \\
LongLive~\citep{yang2025longliverealtimeinteractivelong} & 0.2650 & 0.100 & $-$0.012 & $-$0.018 & \textbf{98.73} & \underline{97.45} & \textbf{99.33} & 61.29 & 71.92 & 85.37 \\
MemFlow~\citep{ji2025memflowflowingadaptivememory} & 0.2644 & 0.090 & $-$0.018 & $-$0.025 & 98.59 & 97.26 & 99.16 & 59.81 & 72.07 & 84.90 \\
SWIFT~\citep{tan2026swiftpromptadaptivememoryefficient} & 0.2668 & 0.106 & $-$0.016 & $-$0.022 & 98.69 & 97.44 & 99.29 & 61.58 & 72.36 & \underline{85.48} \\
Anchor Forcing~\citep{yang2026anchorforcinganchormemory} & 0.2634 & 0.112 & $-$0.020 & $-$0.023 & 97.84 & 96.78 & 98.55 & 60.63 & 72.04 & 84.33 \\
Echo-Forcing~\citep{wu2026echoforcingscenememoryframework} & 0.2606 & 0.036 & $-$0.019 & $-$0.029 & 98.58 & 97.28 & 99.14 & 60.76 & 73.01 & 85.26 \\
Infinity-RoPE (SF)~\citep{yesiltepe2026infinityropeactioncontrollableinfinitevideo} & 0.2597 & 0.095 & $-$0.014 & $-$0.018 & \textbf{98.73} & \textbf{97.53} & \textbf{99.33} & 60.51 & 70.76 & 85.00 \\
Infinity-RoPE (CF)~\citep{yesiltepe2026infinityropeactioncontrollableinfinitevideo} & 0.2565 & 0.094 & $-$0.017 & $-$0.026 & 96.66 & 95.93 & 97.09 & 58.97 & \underline{73.05} & 82.69 \\
\midrule
\multicolumn{11}{l}{\textit{Self Forcing~\citep{huang2025selfforcingbridgingtraintest}}} \\
Ablation (a) & 0.2587 & 0.026 & $-$0.017 & $-$0.034 & 98.65 & 97.27 & 99.16 & 61.04 & 72.54 & 85.25 \\
Ablation (b) & 0.2611 & 0.045 & $-$0.016 & $-$0.033 & 98.35 & 96.98 & 99.08 & 60.72 & 72.05 & 84.89 \\
Ablation (c) & \textbf{0.2801} & \underline{0.206} & \textbf{+0.034} & +0.082 & 98.15 & 96.96 & 99.13 & \underline{61.69} & 72.41 & 85.14 \\
\rowcolor{oursbg} \textbf{\method (ours)} & \underline{0.2798} & \textbf{0.208} & \underline{+0.032} & \underline{+0.087} & 98.29 & 97.15 & 99.18 & \textbf{62.15} & \textbf{73.20} & \textbf{85.51} \\
\midrule
\multicolumn{11}{l}{\textit{Causal Forcing~\citep{zhu2026causalforcingautoregressivediffusion}}} \\
Ablation (a) & 0.2531 & 0.042 & $-$0.018 & $-$0.041 & 97.12 & 96.30 & 97.77 & 57.61 & 70.81 & 82.65 \\
Ablation (b) & 0.2549 & 0.067 & $-$0.014 & $-$0.030 & 96.89 & 96.15 & 97.69 & 57.56 & 70.66 & 82.46 \\
Ablation (c) & 0.2726 & 0.186 & +0.028 & \textbf{+0.094} & 96.95 & 96.26 & 98.05 & 59.33 & 70.62 & 83.10 \\
\rowcolor{oursbg} \textbf{\method (ours)} & 0.2759 & 0.187 & +0.024 & +0.086 & 97.42 & 96.49 & 98.25 & 60.73 & 72.70 & 84.10 \\
\bottomrule
\end{tabular}}
\end{table*}

\begin{figure*}[t]
\centering
\includegraphics[width=\textwidth]{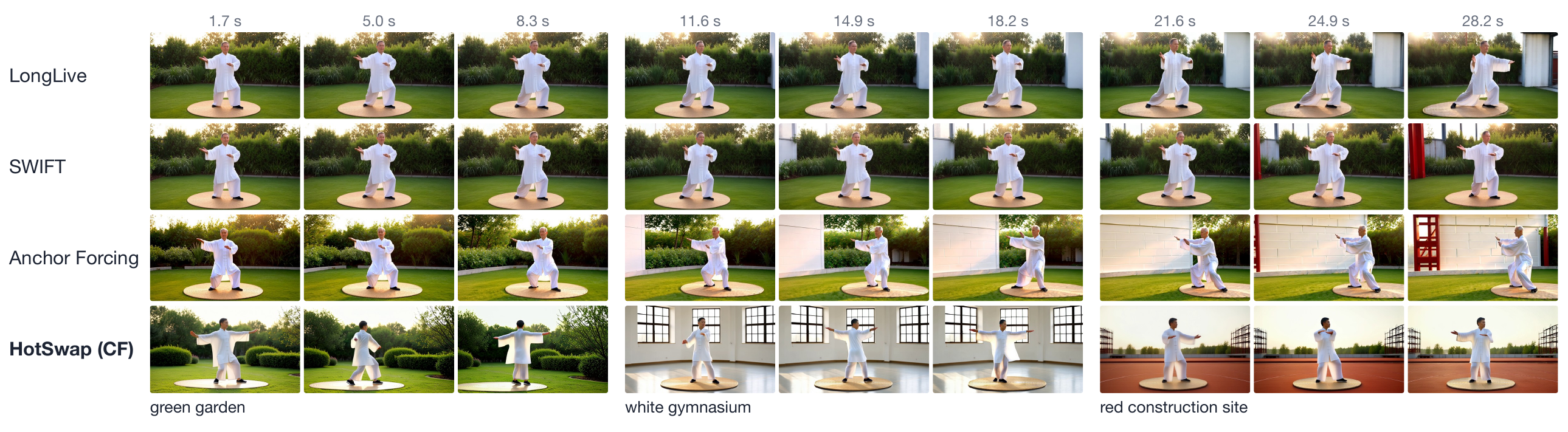}
\caption{\textbf{Background switches on Wan-based generators.} \method runs on Causal Forcing.}
\label{fig:wan_qualitative}
\vspace{-1.5em}
\end{figure*}

\subsection{Benchmark Construction}
\label{sec:benchmark}

\bench contains 150 test sequences, each with four structured prompts and three update boundaries, for 600 prompts in total.
We use state-of-the-art large language models to rewrite VBench source prompts and their extended descriptions into our structured format~\citep{huang2023vbenchcomprehensivebenchmarksuite,huang2024vbenchcomprehensiveversatilebenchmark}.

Table~\ref{tab:benchmark} lists the five groups.
At every boundary, exactly one slot changes; the remaining slots are kept textually fixed.
We verify these slot differences programmatically before generation.
The subject, appearance, and background groups replace content already visible on screen.
The action group serves as a continuation control without abrupt content replacement.
Mixed sequences interleave different single-slot updates, testing the effect of edit order and of accumulated memory changes over time.
\section{Experiments}
\label{sec:exp}

\begin{table*}[t]
\centering
\caption{\textbf{Quantitative results on TaoMate-H3.}}
\label{tab:h3}
\setlength{\tabcolsep}{3.6pt}
\renewcommand{\arraystretch}{1.08}
\resizebox{\textwidth}{!}{%
\begin{tabular}{@{}l *{2}{c} *{2}{c} *{6}{c}@{}}
\toprule
\multirow{2}{*}{Method} & \multicolumn{2}{c}{Text alignment} & \multicolumn{2}{c}{Edit locality} & \multicolumn{6}{c}{Video quality (VBench)} \\
\cmidrule(lr){2-3}\cmidrule(lr){4-5}\cmidrule(l){6-11}
 & CLIP-Align$\uparrow$ & CLIP-Dir$\uparrow$ & $\Delta$CLIP-I$\uparrow$ & $\Delta$DINO$\uparrow$ & Subj.$\uparrow$ & Back.$\uparrow$ & Smooth.$\uparrow$ & Aesth.$\uparrow$ & Imag.$\uparrow$ & Quality$\uparrow$ \\
\midrule
\multicolumn{11}{l}{\textit{TaoMate-H3~\citep{taomate2026}}} \\
Ablation (a) & 0.2435 & 0.038 & $-$0.024 & $-$0.038 & \textbf{97.97} & \textbf{96.90} & \textbf{99.38} & 59.89 & 69.00 & \textbf{84.21} \\
Ablation (b) & 0.2539 & 0.116 & +0.002 & +0.004 & \underline{97.63} & \underline{96.64} & 99.32 & 60.00 & 68.51 & 83.94 \\
Ablation (c) & \textbf{0.2658} & \underline{0.191} & \underline{+0.031} & \underline{+0.086} & 97.34 & 96.60 & \textbf{99.38} & \underline{60.65} & \textbf{69.27} & \underline{84.19} \\
\rowcolor{oursbg} \textbf{\method (ours)} & \underline{0.2653} & \textbf{0.193} & \textbf{+0.032} & \textbf{+0.093} & 97.33 & 96.62 & 99.37 & \textbf{60.69} & \underline{69.04} & 84.14 \\
\bottomrule
\end{tabular}}
\end{table*}

\subsection{Experimental Setup}
\label{sec:setup}

\para{Protocol.}
All experiments use \bench (\cref{sec:benchmark}).
Wan-based generators produce 30-second videos (16\,fps, $832\times480$) with switches at about 10\,s and 20\,s, and use a 21-latent attention window (3 anchor, 15 local, and 3 current latents).
The H3-based generator produces 60-second videos (24\,fps, $864\times480$) as twelve 5-second requests with switches at 15\,s, 30\,s, and 45\,s; its anchor holds the first 12 latents, and the local history keeps the two most recent clean commits.
All methods use BF16 inference.
Segment-level metrics are computed on the actual prompt boundaries recorded during generation.

\para{Metrics.}
We report three groups of metrics, detailed in \cref{sec:supp_metric}.
\emph{Text alignment} (CLIP-Align, CLIP-Dir) measures whether each segment follows its prompt and whether the visual change at a switch follows the prompt change.
\emph{Edit locality} ($\Delta$CLIP-I, $\Delta$DINO) measures whether a switch changes the edited content while preserving the rest of the frame.
\emph{Video quality} reports five VBench dimensions~\citep{huang2023vbenchcomprehensivebenchmarksuite,huang2024vbenchcomprehensiveversatilebenchmark} and their normalized mean, Quality.
Quality drift and dynamic degree are reported in \cref{sec:supp_other_metric}.

\para{Baselines.}
On Wan-based generators, we compare with LongLive~\citep{yang2025longliverealtimeinteractivelong}, MemFlow~\citep{ji2025memflowflowingadaptivememory}, SWIFT~\citep{tan2026swiftpromptadaptivememoryefficient}, Anchor Forcing~\citep{yang2026anchorforcinganchormemory}, Echo-Forcing~\citep{wu2026echoforcingscenememoryframework}, and Infinity-RoPE~\citep{yesiltepe2026infinityropeactioncontrollableinfinitevideo}, using their released weights and cache mechanisms.

\para{Ablations.}
On each backbone, we build up \method in four steps that share our generator and windows.
Ablation (a) keeps the initial anchor and only switches the prompt.
Ablation (b) additionally regenerates the whole anchor under the new prompt, without history masking.
Ablation (c) further adds the mask to both updates, restricting the anchor update to the masked region and masking the old content in the local KV cache, but keeps native temporal positions.
The full \method adds Temporal Anchor Tethering.

\para{Accelerated variants.}
\methodflash and \methodultra, two accelerated implementations of the switch pipeline (\cref{sec:flash}), are evaluated separately for quality and latency in \cref{sec:latency}.

\subsection{Results on Wan-based Models}
\label{sec:wan}

\begin{figure}[t]
\centering
\includegraphics[width=\linewidth]{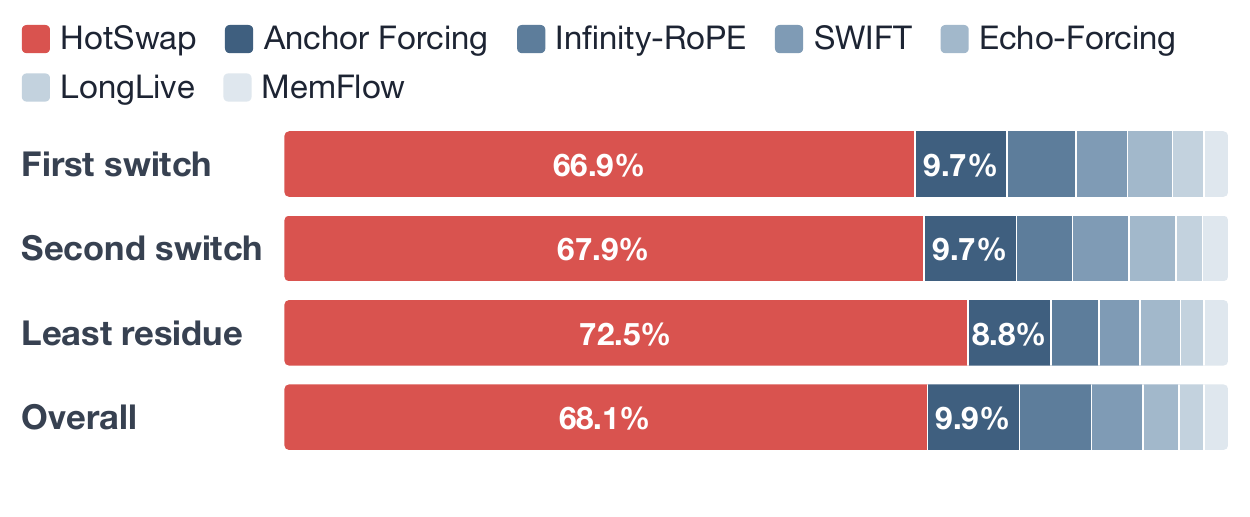}
\caption{\textbf{User study.} Share of votes for each method per question.}
\label{fig:user_study}
\end{figure}

\Cref{tab:wan,fig:wan_qualitative} report quantitative and qualitative results; due to limited space, full qualitative results are in \cref{sec:supp_qualitative}.

\para{Comparison with prior methods.}
\method raises CLIP-Dir to 0.208 and 0.187 on Self Forcing and Causal Forcing, against at most 0.112 for prior methods, and obtains positive edit locality ($\Delta$DINO $+0.087$ and $+0.086$) where all prior methods are negative, while reaching the best Quality (85.51) on Self Forcing.
In \cref{fig:wan_qualitative}, prior methods keep most of the old garden, while \method moves the same performer into each new setting.

\para{Ablations.}
Rebuilding the anchor (a$\to$b) improves CLIP-Dir from 0.026 to 0.045 and from 0.042 to 0.067.
Masking (b$\to$c) further raises it to 0.206 and 0.186 and turns $\Delta$DINO positive, so content outside the edit is preserved.
Tethering (c$\to$\method) keeps the long stream stable: Quality rises from 85.14 to 85.51 and from 83.10 to 84.10, and IQ-Drift falls from 3.91 to 2.66 and from 6.10 to 3.62 (\cref{sec:supp_other_metric}).

\subsection{Results on the H3-based Model}
\label{sec:h3}

\Cref{tab:h3,fig:supp_abl_h3} report the quantitative and qualitative results on TaoMate-H3.
The ablations follow Wan: rebuilding the anchor raises CLIP-Dir from 0.038 to 0.116, and masking raises it to 0.191 and $\Delta$DINO from $+0.004$ to $+0.086$, with Quality on par.
Tethering adds little (0.193 CLIP-Dir), because TaoMate-H3 already modifies the rotary positions of MiniMax-H3 for streaming (\cref{sec:supp_taomate_rope}).

\subsection{Latency Analysis}
\label{sec:latency}

\begin{table*}[t]
\centering
\caption{\textbf{Accelerated variants on Wan-based generators.}}
\label{tab:wan_flash}
\setlength{\tabcolsep}{3.6pt}
\renewcommand{\arraystretch}{1.08}
\resizebox{\textwidth}{!}{%
\begin{tabular}{@{}l *{2}{c} *{2}{c} *{6}{c}@{}}
\toprule
\multirow{2}{*}{Method} & \multicolumn{2}{c}{Text alignment} & \multicolumn{2}{c}{Edit locality} & \multicolumn{6}{c}{Video quality (VBench)} \\
\cmidrule(lr){2-3}\cmidrule(lr){4-5}\cmidrule(l){6-11}
 & CLIP-Align$\uparrow$ & CLIP-Dir$\uparrow$ & $\Delta$CLIP-I$\uparrow$ & $\Delta$DINO$\uparrow$ & Subj.$\uparrow$ & Back.$\uparrow$ & Smooth.$\uparrow$ & Aesth.$\uparrow$ & Imag.$\uparrow$ & Quality$\uparrow$ \\
\midrule
\multicolumn{11}{l}{\textit{Self Forcing~\citep{huang2025selfforcingbridgingtraintest}}} \\
\method & \textbf{0.2798} & \textbf{0.208} & +0.032 & \textbf{+0.087} & 98.29 & 97.15 & 99.18 & 62.15 & 73.20 & 85.51 \\
\methodflash & 0.2776 & 0.207 & \textbf{+0.033} & +0.086 & 98.32 & \textbf{97.44} & \textbf{99.20} & \textbf{62.97} & 73.27 & \textbf{85.78} \\
\methodultra & 0.2773 & 0.205 & +0.031 & \textbf{+0.087} & \textbf{98.34} & \textbf{97.44} & 99.19 & 62.94 & \textbf{73.28} & \textbf{85.78} \\
\midrule
\multicolumn{11}{l}{\textit{Causal Forcing~\citep{zhu2026causalforcingautoregressivediffusion}}} \\
\method & \textbf{0.2759} & \textbf{0.187} & +0.024 & +0.086 & \textbf{97.42} & 96.49 & 98.25 & 60.73 & \textbf{72.70} & 84.10 \\
\methodflash & 0.2729 & 0.185 & \textbf{+0.025} & +0.085 & 97.40 & 96.70 & 98.24 & \textbf{61.50} & 72.62 & \textbf{84.29} \\
\methodultra & 0.2731 & 0.183 & \textbf{+0.025} & \textbf{+0.087} & 97.39 & \textbf{96.71} & \textbf{98.26} & 61.44 & 72.66 & \textbf{84.29} \\
\bottomrule
\end{tabular}}
\end{table*}

\begin{table*}[t]
\centering
\caption{\textbf{Accelerated variants on TaoMate-H3.}}
\label{tab:h3_flash}
\setlength{\tabcolsep}{3.6pt}
\renewcommand{\arraystretch}{1.08}
\resizebox{\textwidth}{!}{%
\begin{tabular}{@{}l *{2}{c} *{2}{c} *{6}{c}@{}}
\toprule
\multirow{2}{*}{Method} & \multicolumn{2}{c}{Text alignment} & \multicolumn{2}{c}{Edit locality} & \multicolumn{6}{c}{Video quality (VBench)} \\
\cmidrule(lr){2-3}\cmidrule(lr){4-5}\cmidrule(l){6-11}
 & CLIP-Align$\uparrow$ & CLIP-Dir$\uparrow$ & $\Delta$CLIP-I$\uparrow$ & $\Delta$DINO$\uparrow$ & Subj.$\uparrow$ & Back.$\uparrow$ & Smooth.$\uparrow$ & Aesth.$\uparrow$ & Imag.$\uparrow$ & Quality$\uparrow$ \\
\midrule
\multicolumn{11}{l}{\textit{TaoMate-H3~\citep{taomate2026}}} \\
\method & \textbf{0.2653} & \textbf{0.193} & \textbf{+0.032} & \textbf{+0.093} & 97.33 & 96.62 & 99.37 & 60.69 & 69.04 & 84.14 \\
\methodflash & 0.2638 & 0.186 & +0.031 & \textbf{+0.093} & 97.29 & 96.60 & 99.36 & 60.65 & 69.02 & 84.11 \\
\methodultra & 0.2644 & 0.191 & +0.028 & +0.085 & \textbf{97.36} & \textbf{96.63} & \textbf{99.38} & \textbf{60.76} & \textbf{69.11} & \textbf{84.19} \\
\bottomrule
\end{tabular}}
\end{table*}

\Cref{tab:latency} breaks one prompt switch into the six stages of \cref{fig:pipeline}; updating the text condition (\textcircled{\scriptsize 1}) has no measurable cost.
We measure every stage in units of the time needed to generate one frame before the switch.
Real-time streaming requires generating each frame faster than it is played; our research setup does not reach this rate without further acceleration, but the unit still converts each stage into the delay a viewer would observe during playback.
Stage \textcircled{\scriptsize 6} is split into transition chunks (\textcircled{\scriptsize 6}a), whose attention uses the more complex mask over the old local history, and generation after that history is evicted (\textcircled{\scriptsize 6}b).

\para{Speed.}
In the original \method, decoding (\textcircled{\scriptsize 2}) and localization (\textcircled{\scriptsize 3}) dominate, and stages \textcircled{\scriptsize 2}--\textcircled{\scriptsize 5} take 117--119 frames on Wan and 292 on H3.
\methodultra reduces them to 13 and 43 frames, \ie, 0.8\,s at 16\,fps and 1.8\,s at 24\,fps, and \methodflash reaches a $4.2$--$4.6\times$ speedup.
The transition chunks cost $1.70\times$ and $1.23\times$ a normal frame, and generation returns to within 3\% of its pre-switch speed after eviction, so the accelerated variants barely interrupt the stream.

\para{Quality.}
\Cref{tab:wan_flash,tab:h3_flash} show that both variants preserve quality: CLIP-Dir and $\Delta$DINO stay within 0.008 of \method, and Quality is on par or higher.

\begin{table}[t]
\centering
\caption{\textbf{Switch latency by pipeline stage.} Stages \textcircled{\scriptsize 2}--\textcircled{\scriptsize 5} are given in frame times and \textcircled{\scriptsize 6} relative to one frame before the switch. U: UltraFlash. $^\dagger$Cold start; $^\ddagger$mixes implementation and protocol effects. The measurement protocol is in \cref{sec:supp_metric}.}
\label{tab:latency}
\setlength{\tabcolsep}{2.5pt}
\resizebox{\linewidth}{!}{%
\begin{tabular}{@{}l *{3}{r} *{3}{r} *{3}{r}@{}}
\toprule
\multirow{2}{*}{Stage} & \multicolumn{3}{c}{Self Forcing} & \multicolumn{3}{c}{Causal Forcing} & \multicolumn{3}{c}{TaoMate-H3} \\
\cmidrule(lr){2-4}\cmidrule(lr){5-7}\cmidrule(l){8-10}
 & Ours$^\dagger$ & Flash & U & Ours$^\dagger$ & Flash & U & Ours$^\dagger$ & Flash & U \\
\midrule
One frame before switch (ms) & 97.8 & 97.5 & 97.5 & 97.6 & 97.6 & 97.5 & 144.8 & 149.5 & 149.3 \\
\midrule
\textcircled{\scriptsize 2} VAE decoding$^\ddagger$ & 25.4 & 2.7 & 0.9 & 25.5 & 2.7 & 0.9 & 183.4 & 15.8 & 4.8 \\
\textcircled{\scriptsize 3} Localization$^\ddagger$ & 85.9 & 19.5 & 6.5 & 88.2 & 19.5 & 6.6 & 74.7 & 13.2 & 4.4 \\
\textcircled{\scriptsize 4} Mask projection & 0.02 & 0.04 & 0.01 & 0.02 & 0.04 & 0.01 & 0.35 & 0.08 & 0.03 \\
\textcircled{\scriptsize 5} Anchor reconstruction & 5.8 & 5.4 & 5.4 & 5.7 & 5.5 & 5.4 & 33.9 & 34.1 & 34.1 \\
\midrule
\textcircled{\scriptsize 6}a Transition chunks & 1.72$\times$ & 1.70$\times$ & 1.70$\times$ & 1.72$\times$ & 1.70$\times$ & 1.70$\times$ & 1.23$\times$ & 1.23$\times$ & 1.23$\times$ \\
\textcircled{\scriptsize 6}b After eviction & 1.02$\times$ & 1.01$\times$ & 1.01$\times$ & 1.02$\times$ & 1.01$\times$ & 1.01$\times$ & 1.02$\times$ & 1.03$\times$ & 1.03$\times$ \\
\bottomrule
\end{tabular}}
\end{table}

\subsection{User Study}
\label{sec:user}

We conducted a user study with 30 participants, each viewing 25 sequences from all five groups of \bench, generated by \method on Self Forcing and by six prior methods.
For each sequence, participants chose the method that best realizes the first switch, the second switch, leaves the least residue of the old content, and is preferred overall.
As shown in \cref{fig:user_study}, \method receives 66.9--72.5\% of the 750 votes per question, against at most 9.9\% for any prior method, with the largest margin on residue.
The preference holds for both the first and the second switch (66.9\% and 67.9\%), so the advantage does not fade as edits accumulate in the stream.
Anchor Forcing, the strongest prior method in CLIP-Dir, is also the runner-up here, which agrees with the ranking of the automatic metrics.

\section{Conclusion}
\label{sec:conclusion}

We studied abrupt prompt switching in streaming video generation, where a user replaces content already on screen while the ongoing motion should continue.
We presented \method, a training-free pipeline that updates the persistent sink and the local KV cache together at each switch.
Regional Anchor Reconstruction regenerates only the grounded region of the anchor with the frozen generator, Selective History Masking hides the same content in recent frames from attention, and Temporal Anchor Tethering keeps the anchor at a fixed temporal distance within the trained range.
On \bench, \method nearly doubles the CLIP-Dir of the strongest prior method, achieves the best edit locality, and keeps VBench quality.
It applies without modification to Wan-based generators and the audio--video TaoMate-H3, and \methodultra prepares a switch within 0.8--1.8\,s of playback.

\para{Limitations.}
A prompt swap is not instantaneous: even \methodultra needs 0.8--1.8\,s to prepare the memory update.
\method also relies on structured prompts to locate the old content.

\section*{LLM Usage Statement}
\label{sec:llm}

We used generative AI tools in two parts of this work.
(1) Data: large language models (ChatGPT and Claude) rewrite VBench source prompts into the structured prompt sequences of our benchmark, as described in Sec.~\ref{sec:benchmark}; the authors reviewed these prompts and verified the slot differences programmatically.
(2) Assistance: LLM assistants (Claude and ChatGPT) helped polish the writing, write code for running the experiments, and assist with figure preparation.
The authors designed the method, experiments, and figure content, verified all text, code, figures, results, and citations, and take full responsibility for the content.

{
    \small
    \bibliographystyle{ieeenat_fullname}
    \bibliography{main}
}

\clearpage
\maketitlesupplementary

\section{Algorithm of \method}
\label{sec:supp_algorithm}

Algorithm~\ref{alg:update} summarizes one prompt switch and the generation of the next chunk, using the notation of \cref{sec:method}.
Besides the sink $\mathcal C^a$, we keep its saved clean latent $z^a$ and the slots $p^a$ under which it was generated; the local KV cache $\mathcal C^\ell$ holds the chunks in the rolling window, each with its saved clean latent $z^r$, slots $p^r$, and one exclusion flag $b_j$ per key (\cref{sec:swap,sec:history}).
$\maskop(z^r,p^r;\Delta)$ covers the stages of \cref{sec:locate} up to pooling: it decodes $z^r$ with the native VAE, grounds and segments the old content named by $\Delta$ in $p^r$ with Grounding DINO and SAM~2, and returns the selected pixel mask, \ie, the object mask $M$ for a subject or appearance switch and the complement $1-M$ of the retained subject mask for a background switch.
$\operatorname{PoolLatent}$ and $\operatorname{PoolToken}$ any-pool a pixel mask to the latent grid of the sink and to the patch tokens of a local chunk.
$\operatorname{NativeStep}_\theta$ is one step of the native sampler of $F_\theta$ applied to the anchor alone, which returns the proposal $\widehat z_{\sigma_{k+1}}$ of \cref{sec:anchor}.

Line~\ref{alg:ln:swap} is the prompt swap (\cref{sec:swap}); an action-only switch skips the memory update and only changes the prompt.
Lines~\ref{alg:ln:locate} and~\ref{alg:ln:locate-local} localize the old content (\cref{sec:locate}).
Lines~\ref{alg:ln:rar-begin}--\ref{alg:ln:rar-end} implement Regional Anchor Reconstruction (\cref{sec:anchor}); line~\ref{alg:ln:rar-end} replaces the entire sink, including the positions outside $M^a$.
Lines~\ref{alg:ln:shm-begin}--\ref{alg:ln:shm-end} implement Selective History Masking (\cref{sec:history}).
Comments in the algorithm give the corresponding equations of \cref{sec:method}; line~\ref{alg:ln:clamp} is Eq.~\eqref{eq:clamp}.
Lines~\ref{alg:ln:gen}--\ref{alg:ln:evict} generate the next chunk (\cref{sec:history}); line~\ref{alg:ln:gen} also applies Temporal Anchor Tethering (\cref{sec:rope}), where cached keys are unrotated and RoPE is applied when attention reads them, so the refreshed sink keeps the coordinates of the original anchor.
For H3, the reference noise in line~\ref{alg:ln:ref} is fixed across steps ($\epsilon_{k+1}=\epsilon_0$); for the distilled Wan sampler, $\epsilon_{k+1}$ is the noise drawn by the native re-noising step and is shared by the proposal and the reference.

The accelerated variants of \cref{sec:flash} change only how $\maskop$ decodes and segments its input; pooling and all later lines are unchanged.
\methodflash localizes one keyframe per temporal unit of the anchor in line~\ref{alg:ln:locate} and of each local chunk in line~\ref{alg:ln:locate-local}, and copies each single-frame mask to the latent positions it represents.
\methodultra uses one keyframe for the whole anchor in line~\ref{alg:ln:locate}, and computes the local mask once on the most recent latent of the window, which replaces the per-chunk masks of line~\ref{alg:ln:locate-local} for the whole local cache.

\begin{algorithm}[ht]
\caption{A prompt switch in \method}
\label{alg:update}
\begin{algorithmic}[1]
\Require Prompts $p^-,p^+$; sink $\mathcal C^a$ with latent $z^a$ and slots $p^a$; local cache $\mathcal C^\ell$ with saved chunks $(z^r,p^r)$ and flags $b_j$; schedule $1\geq\sigma_0>\cdots>\sigma_K=0$
\State $\Delta\gets\operatorname{ChangedSlots}(p^-,p^+)$
    \label{alg:ln:swap}
\If{$\Delta$ contains the subject, appearance, or background slot}
    \State $M^a\gets\operatorname{PoolLatent}\big(\maskop(z^a,p^a;\Delta)\big)$
        \label{alg:ln:locate}
    \State $\widetilde z_{\sigma_0}\gets(1-\sigma_0)z^a+\sigma_0\epsilon_0$
        \Comment{\eqref{eq:initial}}
        \label{alg:ln:rar-begin}
    \For{$k=0,\dots,K-1$}
        \State $\widehat z_{\sigma_{k+1}}\gets\operatorname{NativeStep}_\theta(\widetilde z_{\sigma_k},\sigma_k,p^+)$
        \State $r_{\sigma_{k+1}}\gets(1-\sigma_{k+1})z^a+\sigma_{k+1}\epsilon_{k+1}$
            \Comment{\eqref{eq:reference}}
            \label{alg:ln:ref}
        \State $\widetilde z_{\sigma_{k+1}}\gets M^a\odot\widehat z_{\sigma_{k+1}}+(1-M^a)\odot r_{\sigma_{k+1}}$
            \label{alg:ln:clamp}
    \EndFor
    \State $\widetilde z^a\gets\widetilde z_{\sigma_K}$
    \State $\widetilde{\mathcal C}^a\gets\cleanop_\theta(\widetilde z^a,p^+)$
        \Comment{\eqref{eq:refresh}}
    \State $\mathcal C^a\gets\widetilde{\mathcal C}^a,\quad z^a\gets\widetilde z^a,\quad p^a\gets p^+$
        \label{alg:ln:rar-end}
    \For{each saved chunk $(z^r,p^r)$ in $\mathcal C^\ell$}
        \label{alg:ln:shm-begin}
        \State $m\gets\operatorname{PoolToken}\big(\maskop(z^r,p^r;\Delta)\big)$
            \label{alg:ln:locate-local}
        \State $b_j\gets b_j\lor m_j$ for each key $j$ of $z^r$
            \Comment{\eqref{eq:accumulate}}
            \label{alg:ln:shm-end}
    \EndFor
\EndIf
\State Generate $z_n$ under $p^+$ from $\mathcal C^a$ and $\mathcal C^\ell$ with the logits of Eq.~\eqref{eq:attention}, and with the coordinates $\tau$ of Eq.~\eqref{eq:rope} once more than $S+G+L$ latents exist
    \label{alg:ln:gen}
\State Commit the clean KV of $z_n$ to $\mathcal C^\ell$ with $b_j\gets0$ for its keys, and save $(z_n,p^+)$
\State Evict keys that leave the rolling window, together with their flags
    \label{alg:ln:evict}
\end{algorithmic}
\end{algorithm}

\section{Temporal Positions in TaoMate-H3}
\label{sec:supp_taomate_rope}

\begin{figure*}[t]
    \centering
    \includegraphics[width=\textwidth]{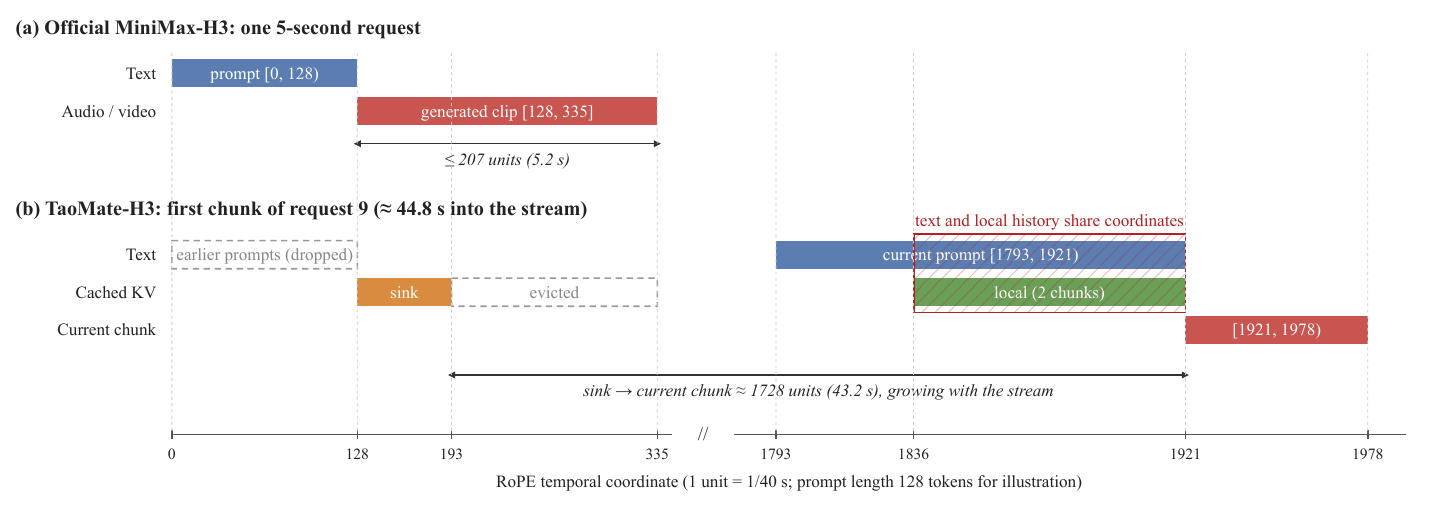}
    \caption{\textbf{Temporal RoPE coordinates.}
    (a) Official MiniMax-H3 on one default 124-frame (5-second) request.
    (b) TaoMate-H3 at the first chunk of request 9; the prompt overlaps the local history (hatched).}
    \label{fig:supp_taomate_rope}
\end{figure*}

MiniMax-H3 packs text, audio, and video tokens into one sequence and applies a three-axis $(t,h,w)$ RoPE to all of them.
All modalities share the temporal axis: text tokens take consecutive integer coordinates, and media coordinates are measured in units of $1/40$\,s, so an audio latent occupies one unit, a video frame $5/3$ units, and the video latents of each 17-frame group are spaced by $\tfrac{5}{3}\times(1,4,4,4,4)$.
TaoMate-H3 keeps this rotary function and the spatial coordinates unchanged, but alters how temporal coordinates are assigned when it turns the model into a streaming generator (\cref{fig:supp_taomate_rope}).

\paragraph{Official MiniMax-H3.}
The official model generates one clip of 5 to 15 seconds per request; TaoMate-H3 uses its default length of 124 frames (about 5 seconds).
The $T$ text tokens take coordinates $0,\dots,T-1$, and the audio and video of the clip start at $T$; a 124-frame clip spans 207 units, and the longest clip about 600 units.
Text and media never share a temporal coordinate, and the largest distance between any two media tokens is bounded by the clip length.

\paragraph{TaoMate-H3.}
TaoMate-H3 generates a stream of 5-second requests, each split into four chunks, with distilled LoRA weights~\citep{taomate2026}.
It changes the temporal layout in three ways.
\begin{itemize}
    \item \emph{One absolute media timeline.} The origin is fixed to the length of the first prompt, and every later request continues the timeline instead of restarting it; continuation requests skip the 5-frame prefix of a standalone request, so each advances by 119 frames ($198.3$ units). By the end of our 60-second streams, media coordinates reach about $T+2{,}390$, four times the span of the longest official clip.
    \item \emph{Absolute cached keys.} Keys are rotated before they enter the cache and keep their positions. The cache retains the video of the first chunk (the 12 anchor latents) as a sink and the audio and video of the two most recent chunks as local history, so the distance between the sink and the current chunk grows with the stream; at the first chunk of request 9 (zero-based, starting at 44.8\,s, at our last switch) it is about 1{,}728 units.
    \item \emph{Re-placed prompts.} The current prompt is not cached; at every request it is re-placed so that it ends exactly where the media of the current request begins, \ie, at $[s-T, s)$ for request start $s$.
\end{itemize}

\paragraph{Overlap of text and local history.}
Because the prompt is right-aligned to the current request, it occupies the coordinates just before $s$, which are also the coordinates of the most recent media.
In the example of \cref{fig:supp_taomate_rope}, which assumes a 128-token prompt and shows the first chunk of request 9 in our 60-second setting, the prompt covers $[1793,1921)$ and the local history covers $[1836,1921)$; the two share 85 units of the temporal axis.
The overlap is not specific to this example: in every continuation request, the local history of the first two chunks reaches back before $s$ (by 85 and 28.3 units), so the prompt shares temporal coordinates with the most recent frames.

\paragraph{Interaction with Temporal Anchor Tethering.}
Temporal Anchor Tethering (\cref{sec:rope}) re-indexes the anchor, the local history, and the current chunk so that the anchor stays at a fixed gap $G$ from the current chunk.
It is designed for a temporal axis that holds only these visual tokens, as in the Wan-based generators: there the prompt enters through cross-attention and carries no RoPE coordinate, so Eq.~\eqref{eq:rope} covers every token that RoPE rotates.
In TaoMate-H3, the prompt shares the temporal axis with the media.
Because RoPE depends only on coordinate differences, we keep the prompt and the current chunk at the coordinates TaoMate-H3 assigns and re-index only the cached keys; the prompt thus stays at $[s-T,s)$, together with its overlap with the local history.
The local history already directly precedes the current chunk on the TaoMate-H3 timeline, so tethering in effect moves only the anchor: instead of drifting to about 1{,}728 units before the current chunk, it stays $G=40$ latents (about 227 units) before the local history.

\paragraph{Why tethering helps less on TaoMate-H3.}
Tethering targets two problems of absolute indices (\cref{sec:rope}): an anchor that drifts away from the current chunk, and coordinates that extrapolate beyond the training range and degrade quality.
We attribute its small gain on TaoMate-H3 (\cref{tab:h3}) to two properties of this generator.
First, TaoMate-H3 already modifies the rotary positions of MiniMax-H3 for streaming, and its LoRA is distilled with causal streaming rollouts~\citep{taomate2026} on this modified layout, so the generator has, to some extent, adapted to an anchor whose distance grows with the stream.
Second, the MiniMax-H3 base model appears robust to extrapolated temporal coordinates: although media coordinates grow to about four times the span of the longest official clip, image quality does not degrade over our 60-second streams even without tethering (negative IQ-Drop of ablation (c) in \cref{tab:h3_other_metric}), leaving little drift for tethering to correct.
On the Wan-based generators, in contrast, image quality drops over the stream without tethering (IQ-Drop 2.08 and 4.43 for ablation (c)), and tethering removes this drop ($-0.31$ and $-0.52$) while raising Quality from 85.14 to 85.51 and from 83.10 to 84.10 (\cref{sec:wan}, \cref{tab:wan_other_metric}).

\section{Metric Details}
\label{sec:supp_metric}

All metrics are computed on the generated videos at the prompt boundaries recorded during generation.
Each metric is first averaged over the segments or switches of a video, then over the 150 videos of \bench, so that every sequence has the same weight.
Our own metrics (CLIP-Align, CLIP-Dir, CLIP-I, and DINO) share one configuration: CLIP features come from CLIP ViT-L/14~\citep{radford2021learningtransferablevisualmodels} (\texttt{openai/clip-vit-large-patch14}), and DINO features from the CLS token of DINO ViT-B/16~\citep{caron2021emergingpropertiesselfsupervisedvision}; all features are L2-normalized.
The VBench dimensions are computed with the official VBench implementation and its default models, so that their scores follow the VBench protocol.

\subsection{Text Alignment}
\label{sec:supp_metric_text}

\para{CLIP text.}
The text of a prompt segment consists of its content slots, \ie, subject, appearance, action, foreground, and background, each rendered as one sentence.
The other slots describe how the scene is filmed rather than what is on screen and are left out.

\para{CLIP-Align.}
For a segment $[a,b)$ generated under prompt $p$, we take 16 uniformly spaced frames $x_1,\dots,x_{16}$ including both endpoints and average their cosine similarity to the CLIP text,
\begin{equation}
    \text{CLIP-Align}=\frac{1}{16}\sum_{i=1}^{16} f(x_i)^\top g(p),
\end{equation}
where $f$ and $g$ are the CLIP image and text encoders.
This is the segment-wise CLIP score used to evaluate interactive prompt switching in LongLive~\citep{yang2025longliverealtimeinteractivelong} and MemFlow~\citep{ji2025memflowflowingadaptivememory}.
It measures whether each segment matches its own prompt, but it cannot tell whether a switch took place: consecutive prompts in \bench differ in a single slot, so a segment that keeps the old content still scores well against the new prompt.

\para{CLIP-Dir.}
CLIP-Dir measures whether the visual change at a switch follows the textual change.
For a switch from $p^-$ to $p^+$ at time $t$, we take four uniformly spaced frames from the window $[t-1,t)$\,s before the switch and from the window $[t+2,t+4)$\,s after it, and average their CLIP image features into $\bar f^-$ and $\bar f^+$.
The later window starts 2\,s after the switch, so that it scores the new content after the transition has settled.
Then
\begin{equation}
    \text{CLIP-Dir}=\cos\big(\bar f^+-\bar f^-,\ g(p^+)-g(p^-)\big),
\end{equation}
which is set to 0 if the video does not change at all.
This follows the transition score of CAT-Bench~\citep{lo2025promptprogressiontamingvideo}, computed on windows around each switch instead of on the first and last frames of a clip, and the directional CLIP similarity used in text-guided editing~\citep{gal2021stylegannadaclipguideddomainadaptation,brooks2023instructpix2pixlearningfollowimage}.
Taking differences cancels the content shared by both windows and both prompts and leaves the edited slot.
A method that keeps the old content produces a visual difference that is small or unrelated to the text difference and scores near zero, as ablation (a) does in \cref{tab:wan,tab:h3}; a method that changes the edited content toward the new prompt scores positive.
CLIP-Dir thus captures the responsiveness to a switch that CLIP-Align misses.

\subsection{Edit Locality}
\label{sec:supp_metric_locality}

Edit locality asks whether a switch changes the edited content while keeping the rest of the frame.

\para{Full-frame similarity.}
For each switch at time $t$, we take four uniformly spaced frames from each of the windows $[t-1,t-0.5)$ and $[t+0.5,t+1)$\,s, which exclude the transition itself.
For each encoder, the frame features of a window are averaged and normalized again, and CLIP-I and DINO are the cosine similarities between the two window features.
DINO uses the VBench preprocessing~\citep{huang2023vbenchcomprehensivebenchmarksuite} at $224\times224$.

\para{Masked similarity.}
We then remove the region of the edited slot from the same frames and recompute both similarities.
The region is localized with the pipeline of \cref{sec:locate}: Grounding DINO~\citep{liu2024groundingdinomarryingdino} selects the highest-scoring box for the edited content on the middle frame of the window, and SAM~2~\citep{ravi2024sam2segmentimages} segments it and propagates the mask over the window in both directions.
The window before the switch is queried with the old content and the window after it with the new content, so that each window removes the content it actually shows.
A subject switch removes the subject, an appearance switch removes the changed appearance region, and a background switch removes everything except the subject.
An action switch removes nothing, so its masked and full similarities coincide.
Removed pixels are filled with gray, and a video is excluded from the masked scores if any of its switches leaves an empty remaining region.
The same localization is applied to the videos of all methods.

\para{$\Delta$CLIP-I and $\Delta$DINO.}
Both scores are the masked minus the full-frame similarity,
\begin{equation}
    \Delta\text{CLIP-I}=\text{CLIP-I}_{\text{masked}}-\text{CLIP-I}_{\text{full}},
\end{equation}
and likewise for DINO.
The full-frame similarity drops for any change, whether it is the intended edit or an unintended change elsewhere, while the masked similarity only sees the region that should be preserved.
Their difference is therefore positive when the frames change as a whole but stay similar outside the edited region, \ie, when the change is concentrated on the edited content.
Measuring preservation outside the edit mask follows image-editing benchmarks~\citep{ju2023directinversionboostingdiffusionbased}; we use CLIP and DINO features rather than pixel metrics because a moving video is not pixel-aligned across a switch.

\subsection{Video Quality}
\label{sec:supp_metric_quality}

We follow VBench~\citep{huang2023vbenchcomprehensivebenchmarksuite,huang2024vbenchcomprehensiveversatilebenchmark} and report the five quality dimensions that LongLive~\citep{yang2025longliverealtimeinteractivelong} uses for interactive long videos, all with the official implementations: subject consistency, background consistency, motion smoothness (AMT~\citep{li2023amtallpairsmultifieldtransforms}), aesthetic quality (LAION aesthetic predictor~\citep{laion2022aesthetic}), and imaging quality (MUSIQ~\citep{ke2021musiqmultiscaleimagequality}).

\para{Segment-wise consistency.}
A content switch is meant to change the subject or the background, so scoring consistency over the whole video would penalize a successful switch.
We therefore split each video at its prompt boundaries and evaluate subject and background consistency within each segment with VBench-Long.
Each segment is divided into 2-second clips; the score averages the consistency within clips (DINO for subject, CLIP for background) and the consistency across clips (DINOv2~\citep{oquab2024dinov2learningrobustvisual} for subject, DreamSim~\citep{fu2023dreamsim} for background) with equal weights, using the official VBench-Long configuration.
Motion smoothness, aesthetic quality, and imaging quality do not depend on segment identity and are computed on the whole video.

\para{Quality.}
Each dimension is min--max normalized with the VBench constants (subject consistency $[0.1462,1]$, background consistency $[0.2615,1]$, motion smoothness $[0.706,0.9975]$, aesthetic and imaging quality $[0,1]$), and Quality is the equally weighted mean of the five normalized dimensions.
It excludes dynamic degree and is not the official VBench Quality score.

\subsection{Quality Drift and Dynamic Degree}
\label{sec:supp_metric_drift}

\para{IQ-Drop and IQ-Drift.}
These diagnostics measure whether image quality degrades as the stream goes on, the failure that Temporal Anchor Tethering targets (\cref{sec:rope}).
Following FramePack~\citep{zhang2025framecontextpackingdrift}, we score every frame in the first and the last 15\% of a video with the VBench imaging-quality model (MUSIQ) and average each window, giving $\text{IQ}_{\text{start}}$ and $\text{IQ}_{\text{end}}$.
IQ-Drift is the per-video absolute difference $|\text{IQ}_{\text{start}}-\text{IQ}_{\text{end}}|$, and IQ-Drop is the signed difference $\text{IQ}_{\text{start}}-\text{IQ}_{\text{end}}$, which is positive when quality decreases toward the end and negative when it improves.
Both are averaged over videos and reported on the VBench imaging-quality scale multiplied by 100; lower values indicate a more stable stream.
They serve as diagnostics rather than quality scores: the first and last 15\% are generated under different prompts, so part of the difference reflects the change of content, and a video that never responds to a switch can also drift little.
We therefore compare them only across methods on the same prompt sequences and together with Quality and the text-alignment metrics.

\para{Dynamic degree.}
Dynamic degree is the VBench motion measure based on RAFT optical flow~\citep{teed2020raftrecurrentallpairsfield}, computed on the whole video.
We report it without a preferred direction.
A higher value can come from richer motion but also from flicker or abrupt changes at a switch, and a lower value can come from calm motion but also from a frozen stream; the appropriate amount of motion also differs across prompts.
It serves as a reference to check that a method neither freezes the video nor gains quality by suppressing motion, and it is not part of Quality.

\subsection{Reporting}

\para{Notation in the result tables.}
Video-quality columns are scaled by 100.
\textbf{Bold} and \underline{underline} mark the best and second-best entries among all rows; ties for the best are all in bold.

\para{Latency protocol.}
\Cref{tab:latency} reports means over 15 paired sequences (subject, appearance, and background switches, five each) with one prompt switch.
Updating the condition (\textcircled{\scriptsize 1}) has no measurable cost.
Stage \textcircled{\scriptsize 6} is split into the transition chunks that still hold the masked old local history (\textcircled{\scriptsize 6}a) and generation after that history is evicted (\textcircled{\scriptsize 6}b).
Wan runs on one RTX PRO 6000 at $832\times480$ with five transition chunks of three latents.
H3 runs on two RTX PRO 6000 with tensor parallelism at $864\times480$ with joint audio--video generation and two transition chunks of ten latents.

\section{Quality Drift and Dynamic Degree}
\label{sec:supp_other_metric}

\begin{table}[t]
\centering
\caption{\textbf{Quality drift and dynamic degree on Wan-based generators.}}
\label{tab:wan_other_metric}
\setlength{\tabcolsep}{4pt}
\begin{tabular}{@{}l ccc@{}}
\toprule
\multirow{2}{*}{Method} & \multicolumn{2}{c}{Quality drift} & \multirow{2}{*}{Dyn.} \\
\cmidrule(lr){2-3}
 & IQ-Drop$\downarrow$ & IQ-Drift$\downarrow$ & \\
\midrule
\multicolumn{4}{l}{\textit{Prior methods}} \\
LongLive~\citep{yang2025longliverealtimeinteractivelong} & 0.79 & 2.85 & 0.074 \\
MemFlow~\citep{ji2025memflowflowingadaptivememory} & 1.20 & 2.92 & 0.136 \\
SWIFT~\citep{tan2026swiftpromptadaptivememoryefficient} & $-$0.05 & \underline{2.27} & 0.066 \\
Anchor Forcing~\citep{yang2026anchorforcinganchormemory} & 0.76 & 3.61 & 0.386 \\
Echo-Forcing~\citep{wu2026echoforcingscenememoryframework} & 0.04 & \textbf{2.20} & 0.189 \\
Infinity-RoPE (SF)~\citep{yesiltepe2026infinityropeactioncontrollableinfinitevideo} & \underline{$-$0.39} & 2.64 & 0.179 \\
Infinity-RoPE (CF)~\citep{yesiltepe2026infinityropeactioncontrollableinfinitevideo} & $-$0.36 & 3.77 & 0.636 \\
\midrule
\multicolumn{4}{l}{\textit{Self Forcing~\citep{huang2025selfforcingbridgingtraintest}}} \\
Ablation (a) & 1.64 & 3.47 & 0.149 \\
Ablation (b) & 2.81 & 4.48 & 0.160 \\
Ablation (c) & 2.08 & 3.91 & 0.148 \\
\rowcolor{oursbg} \textbf{\method (ours)} & $-$0.31 & 2.66 & 0.139 \\
\methodflash & 0.43 & 2.70 & 0.139 \\
\methodultra & 0.43 & 2.80 & 0.141 \\
\midrule
\multicolumn{4}{l}{\textit{Causal Forcing~\citep{zhu2026causalforcingautoregressivediffusion}}} \\
Ablation (a) & 4.61 & 6.25 & 0.437 \\
Ablation (b) & 5.01 & 6.38 & 0.443 \\
Ablation (c) & 4.43 & 6.10 & 0.386 \\
\rowcolor{oursbg} \textbf{\method (ours)} & \textbf{$-$0.52} & 3.62 & 0.352 \\
\methodflash & 0.05 & 3.66 & 0.377 \\
\methodultra & 0.11 & 3.82 & 0.380 \\
\bottomrule
\end{tabular}
\end{table}

\begin{table}[t]
\centering
\caption{\textbf{Quality drift and dynamic degree on TaoMate-H3.}}
\label{tab:h3_other_metric}
\setlength{\tabcolsep}{4pt}
\begin{tabular}{@{}l ccc@{}}
\toprule
\multirow{2}{*}{Method} & \multicolumn{2}{c}{Quality drift} & \multirow{2}{*}{Dyn.} \\
\cmidrule(lr){2-3}
 & IQ-Drop$\downarrow$ & IQ-Drift$\downarrow$ & \\
\midrule
\multicolumn{4}{l}{\textit{TaoMate-H3~\citep{taomate2026}}} \\
Ablation (a) & $-$0.66 & \textbf{3.23} & 0.384 \\
Ablation (b) & $-$0.80 & 5.02 & 0.386 \\
Ablation (c) & \textbf{$-$1.74} & \underline{4.02} & 0.382 \\
\rowcolor{oursbg} \textbf{\method (ours)} & $-$1.17 & 4.29 & 0.382 \\
\methodflash & $-$0.93 & 4.34 & 0.387 \\
\methodultra & \underline{$-$1.27} & \underline{4.02} & 0.382 \\
\bottomrule
\end{tabular}
\end{table}

\Cref{tab:wan_other_metric,tab:h3_other_metric} report two additional diagnostics for the methods in \cref{tab:wan,tab:h3,tab:wan_flash,tab:h3_flash}.
\emph{Quality drift} (IQ-Drop and IQ-Drift) measures whether image quality degrades over the stream, and \emph{dynamic degree} is reported without a preferred direction; both are defined in \cref{sec:supp_metric_drift}.

\section{Additional Qualitative Results}
\label{sec:supp_qualitative}

\begin{figure*}[p]
\centering
\includegraphics[width=\textwidth]{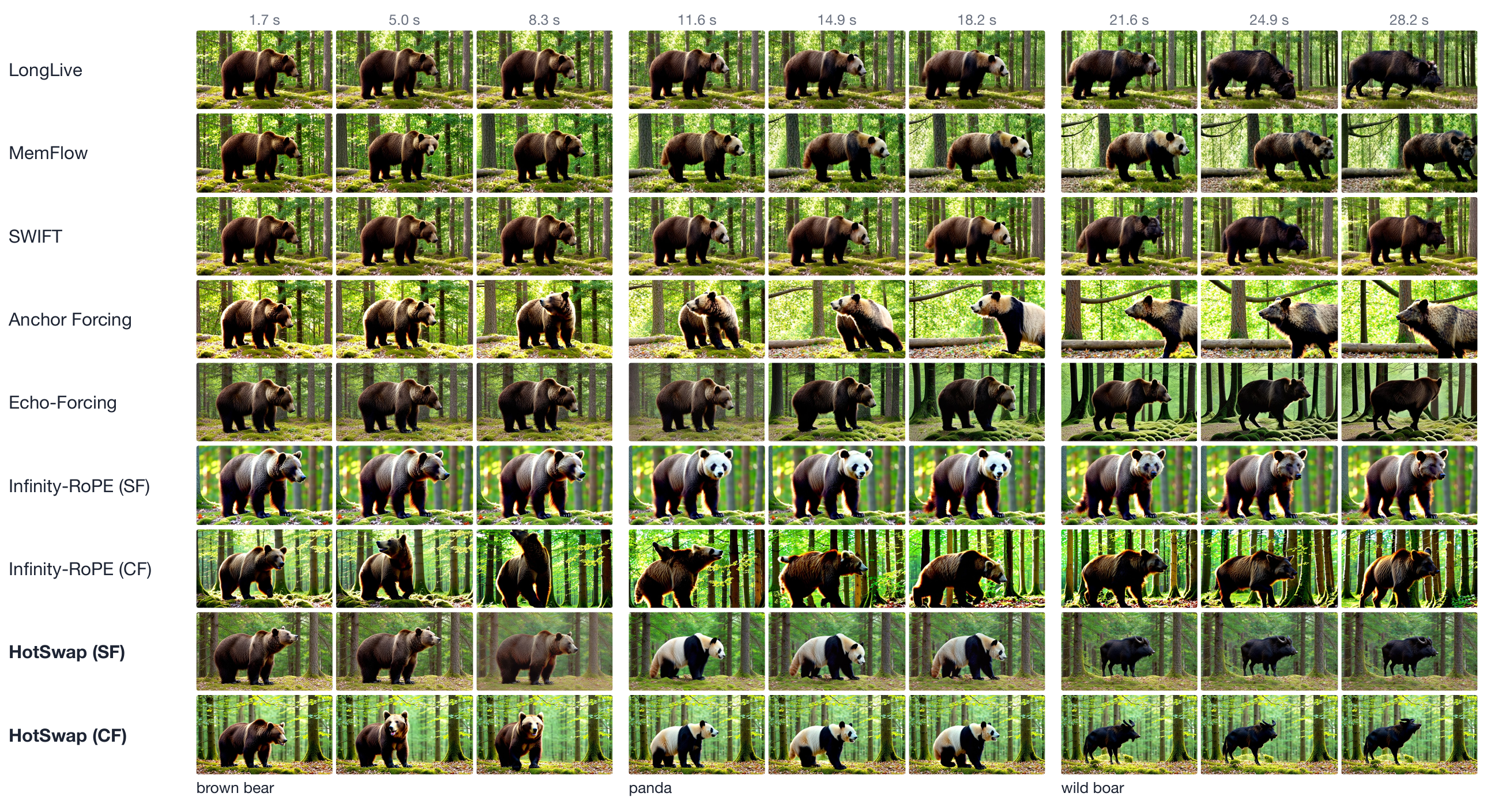}
\caption{\textbf{Comparison with prior methods: subject switch.}}
\label{fig:supp_qual_subject_016}
\end{figure*}

\begin{figure*}[p]
\centering
\includegraphics[width=\textwidth]{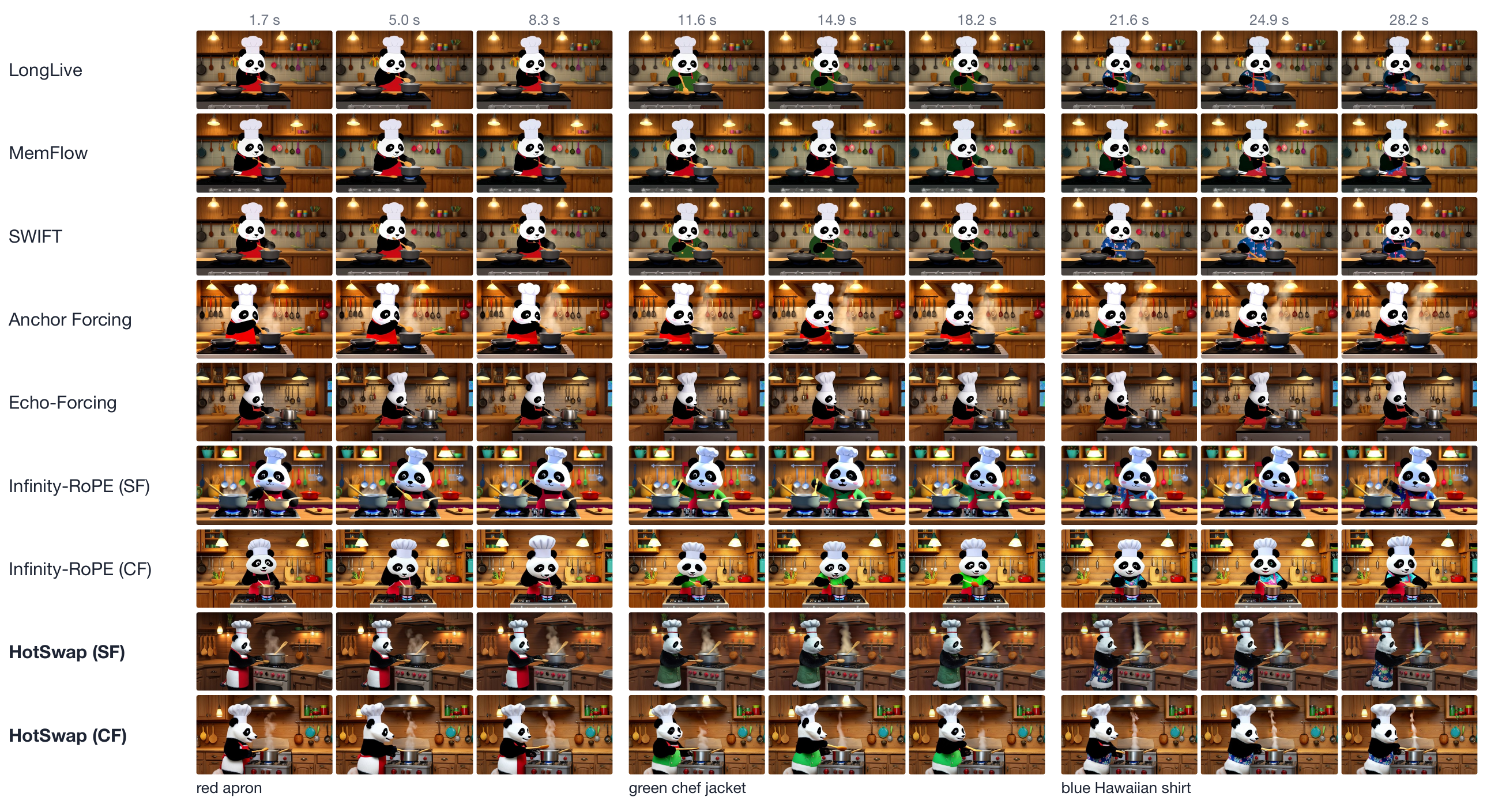}
\caption{\textbf{Comparison with prior methods: appearance switch.}}
\label{fig:supp_qual_appearance_024}
\end{figure*}

\begin{figure*}[p]
\centering
\includegraphics[width=\textwidth]{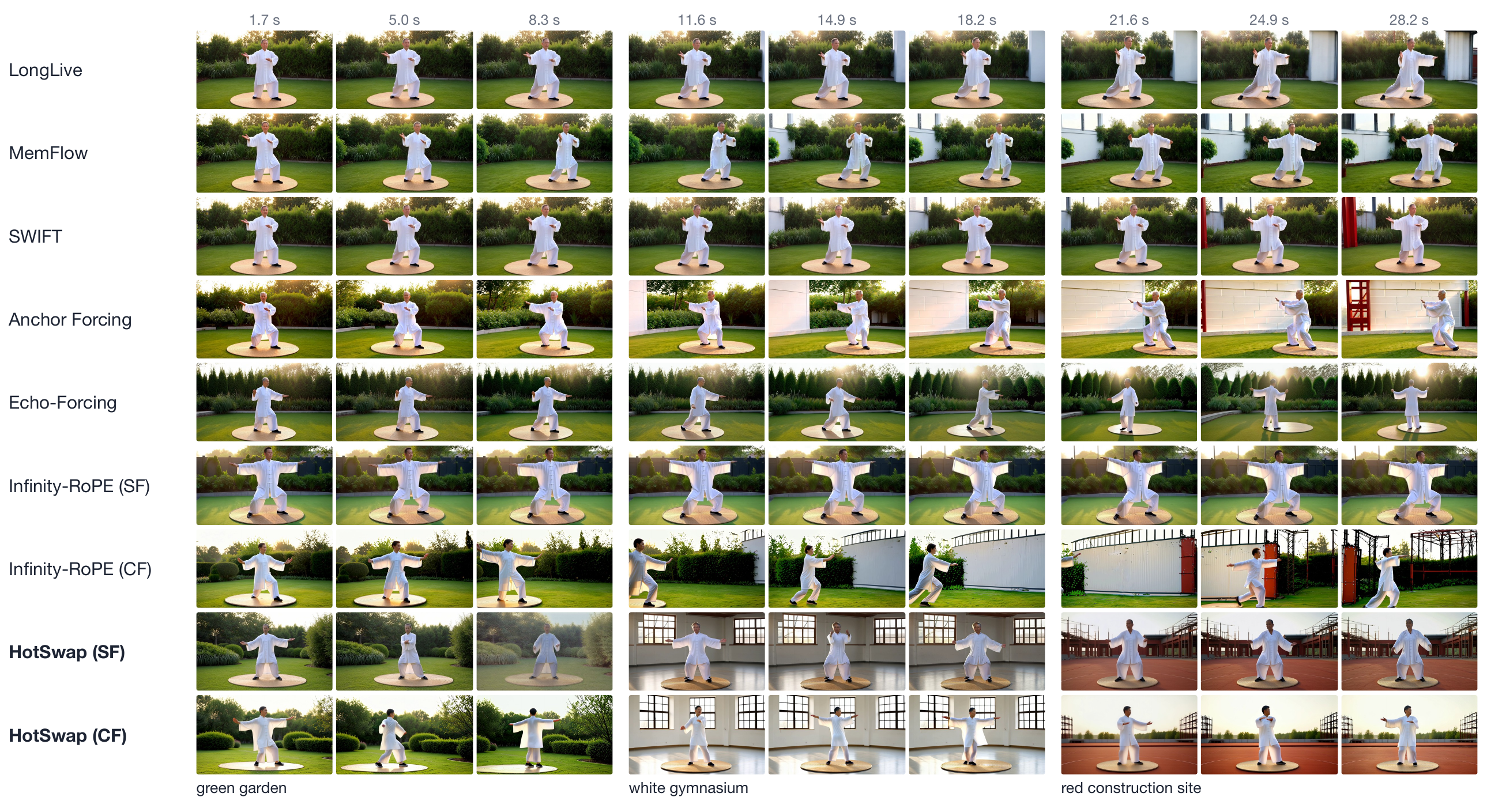}
\caption{\textbf{Comparison with prior methods: background switch.}}
\label{fig:supp_qual_background_030}
\end{figure*}

\begin{figure*}[p]
\centering
\includegraphics[width=\textwidth]{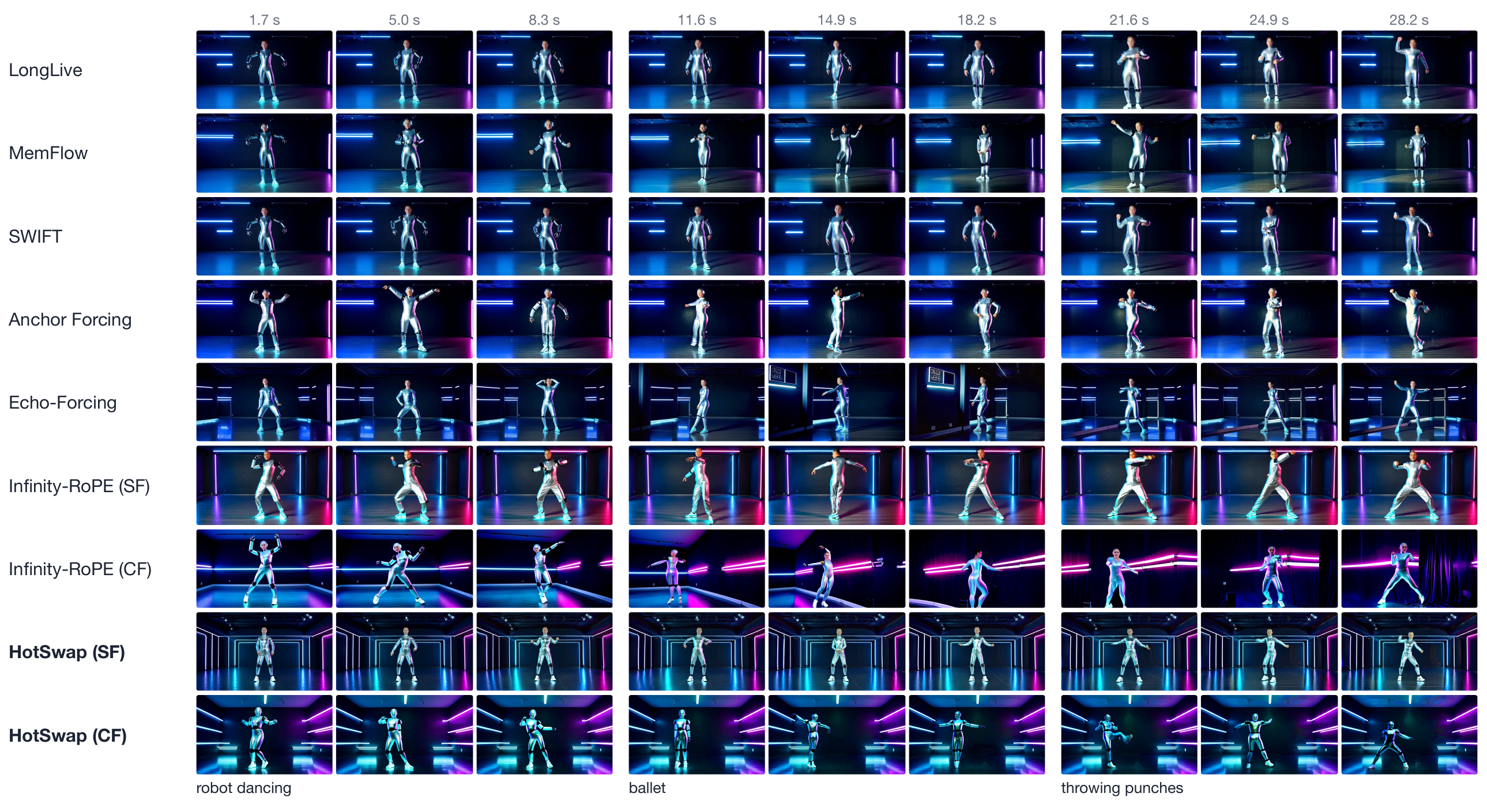}
\caption{\textbf{Comparison with prior methods: action switch.}}
\label{fig:supp_qual_action_008}
\end{figure*}

\begin{figure*}[p]
\centering
\includegraphics[width=\textwidth]{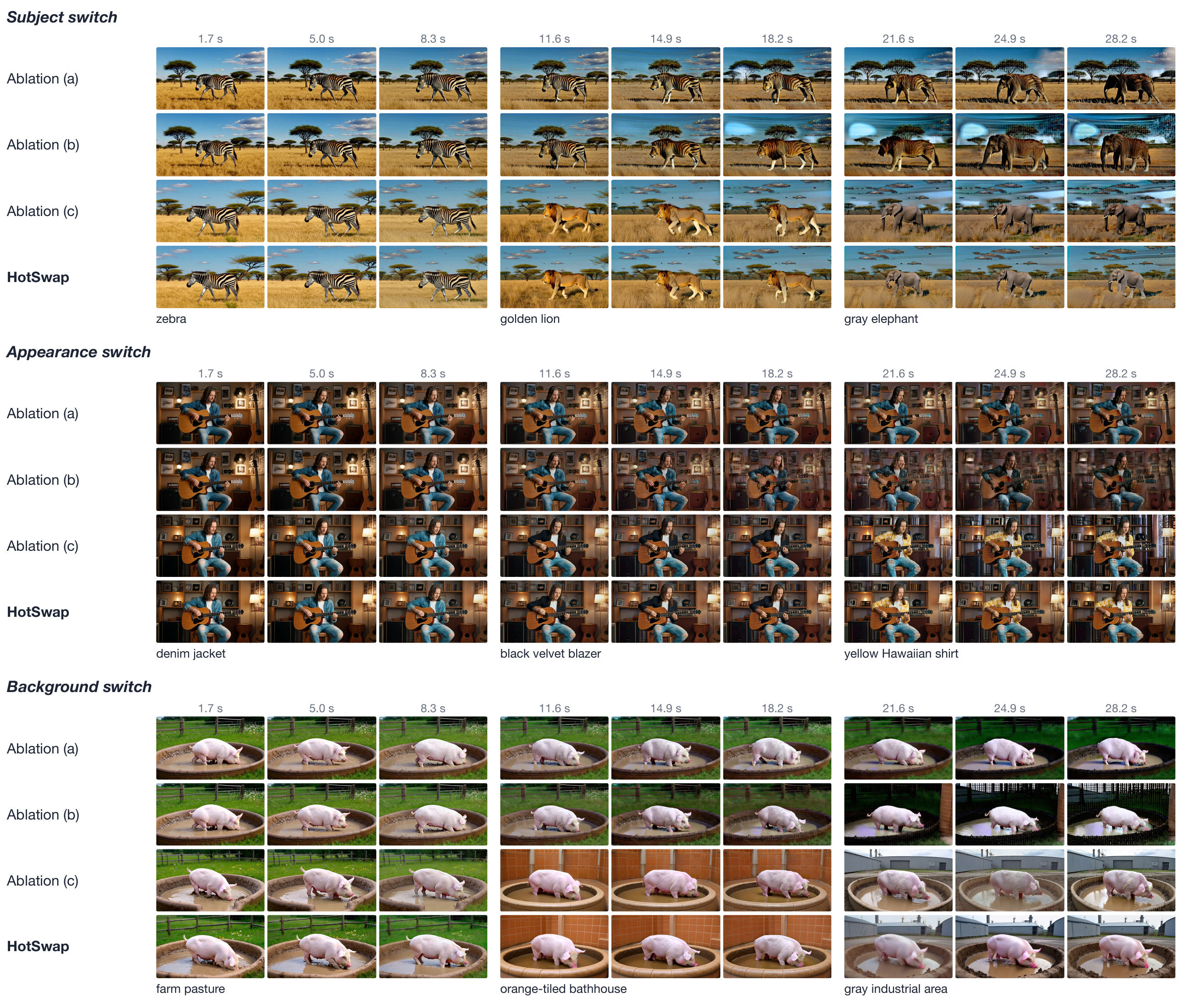}
\caption{\textbf{Ablations on Self Forcing.}}
\label{fig:supp_abl_sf}
\end{figure*}

\begin{figure*}[p]
\centering
\includegraphics[width=\textwidth]{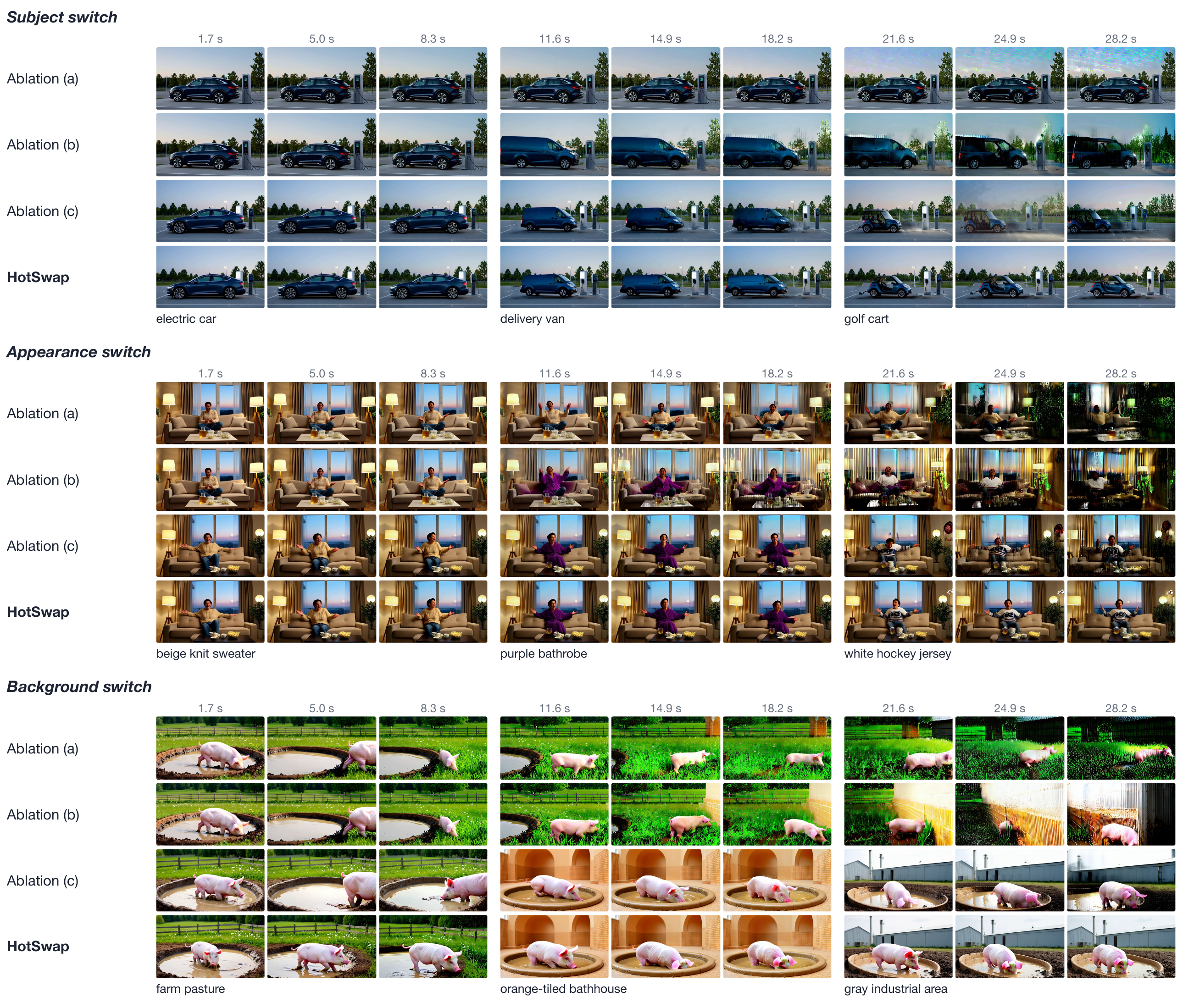}
\caption{\textbf{Ablations on Causal Forcing.}}
\label{fig:supp_abl_cf}
\end{figure*}

\begin{figure*}[p]
\centering
\includegraphics[width=\textwidth]{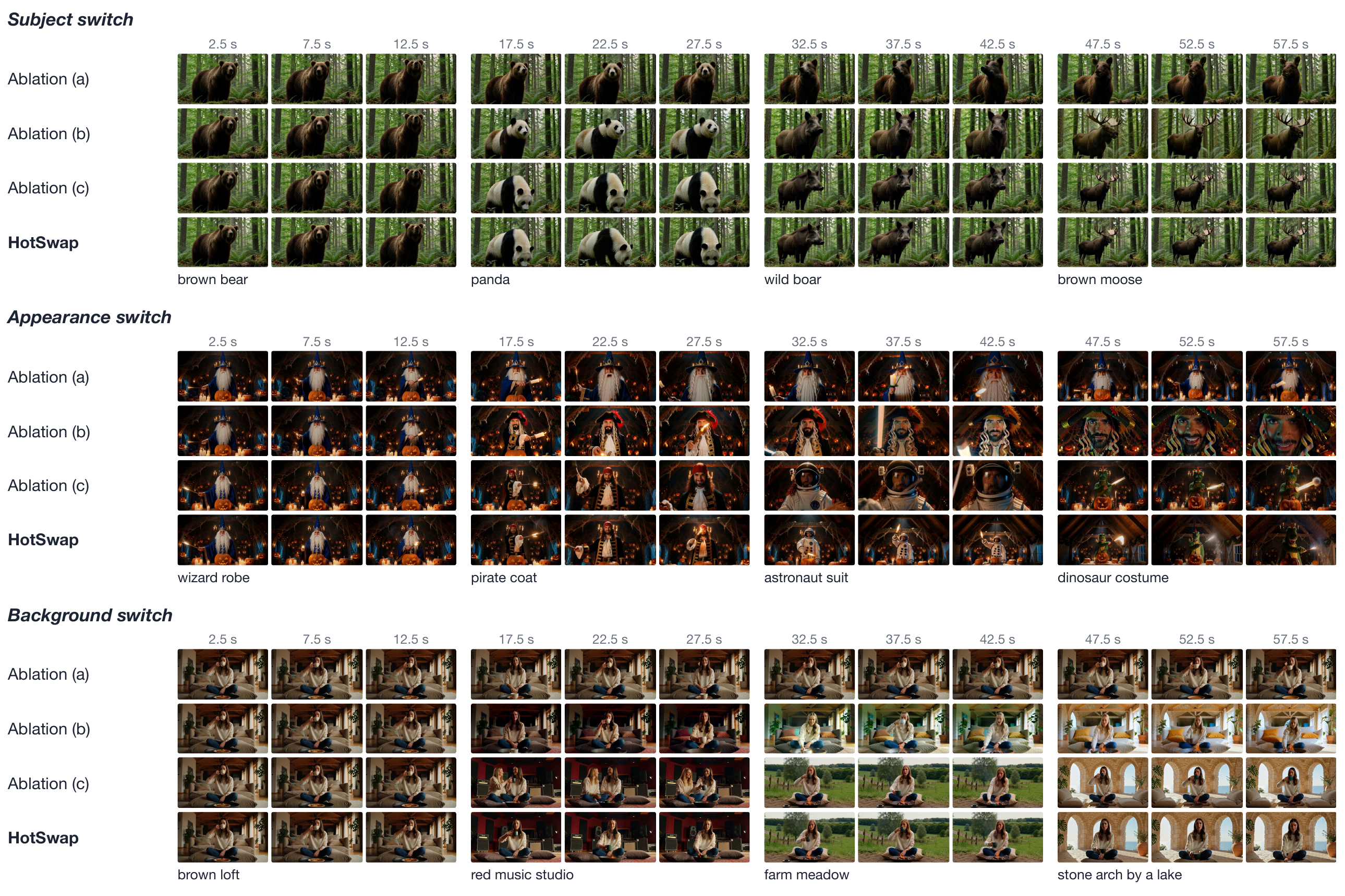}
\caption{\textbf{Ablations on TaoMate-H3.}}
\label{fig:supp_abl_h3}
\end{figure*}

\begin{figure*}[p]
\centering
\includegraphics[width=\textwidth]{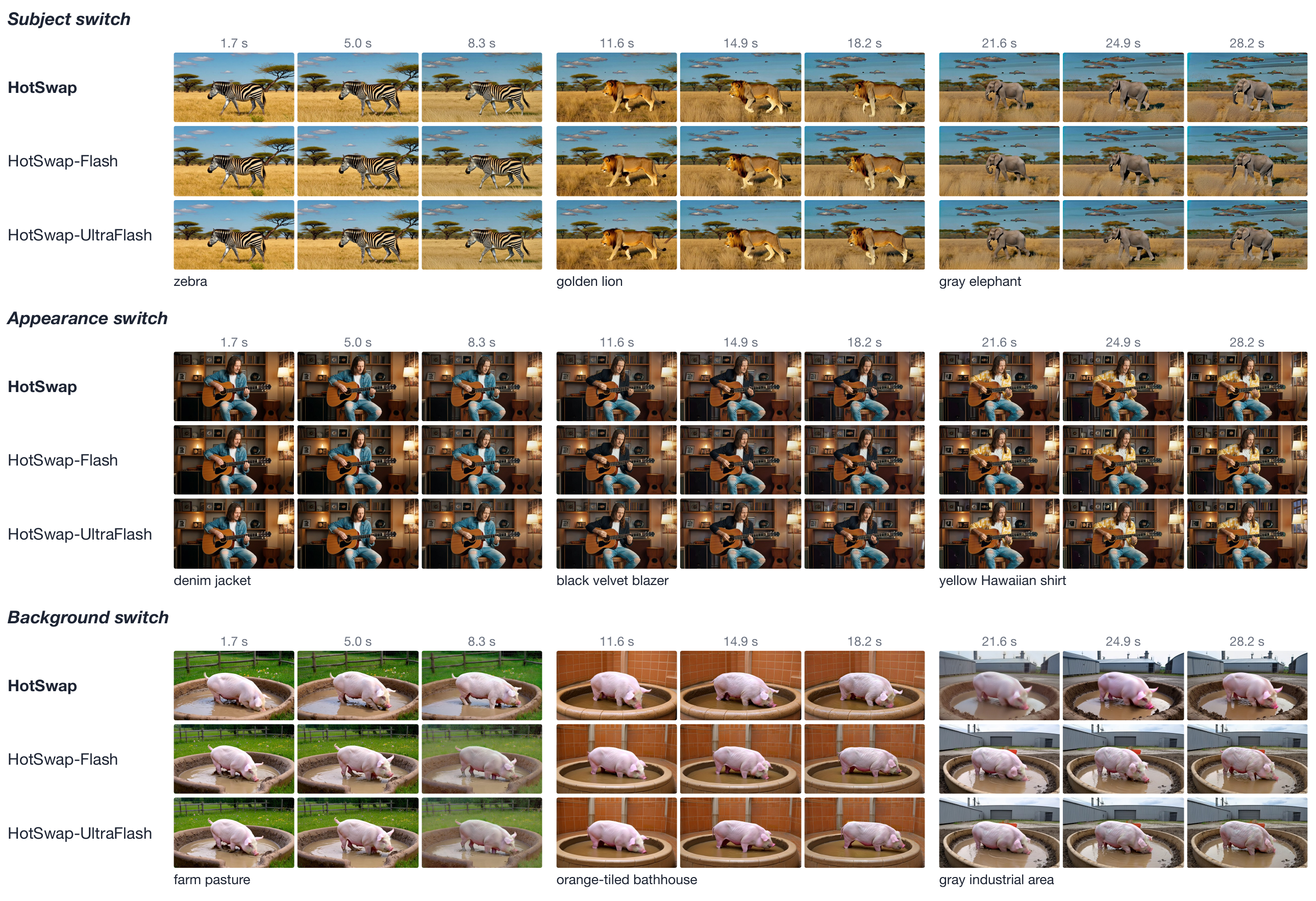}
\caption{\textbf{Accelerated variants on Self Forcing.}}
\label{fig:supp_flash_sf}
\end{figure*}

\begin{figure*}[p]
\centering
\includegraphics[width=\textwidth]{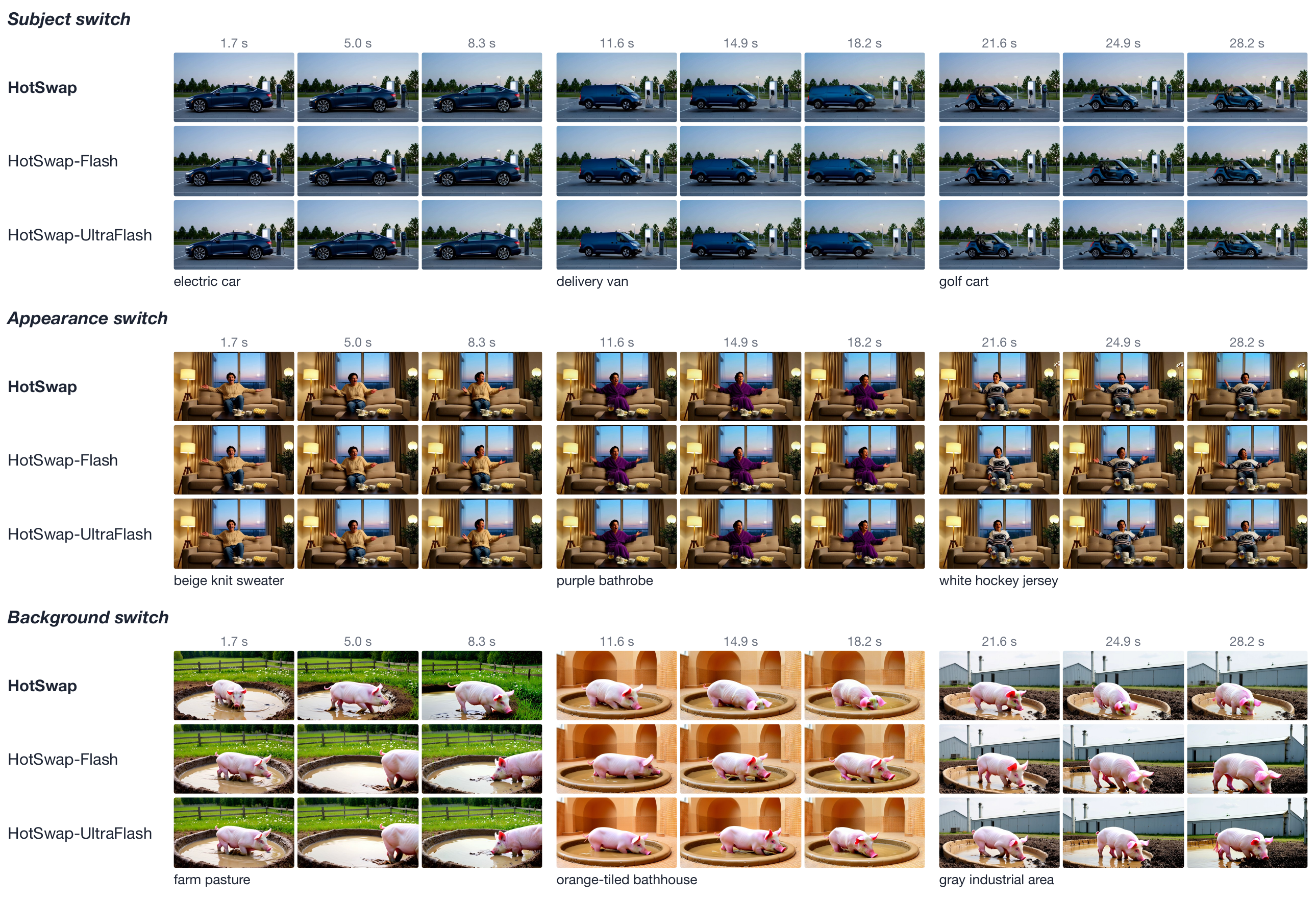}
\caption{\textbf{Accelerated variants on Causal Forcing.}}
\label{fig:supp_flash_cf}
\end{figure*}

\begin{figure*}[p]
\centering
\includegraphics[width=\textwidth]{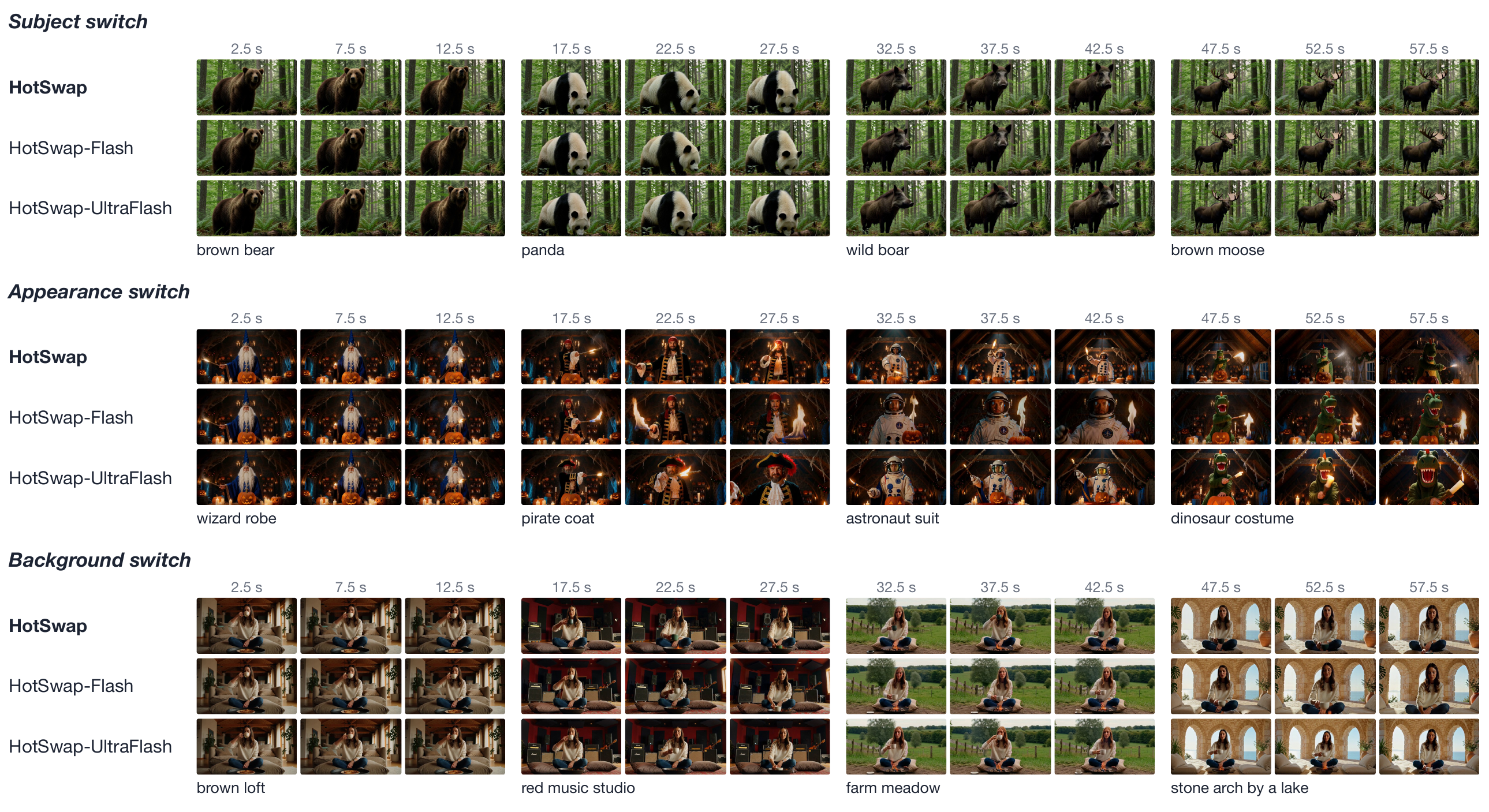}
\caption{\textbf{Accelerated variants on TaoMate-H3.}}
\label{fig:supp_flash_h3}
\end{figure*}

\Cref{fig:supp_qual_subject_016,fig:supp_qual_appearance_024,fig:supp_qual_background_030,fig:supp_qual_action_008} compare \method with all prior methods on Wan-based generators.
\Cref{fig:supp_abl_sf,fig:supp_abl_cf,fig:supp_abl_h3} show Ablations (a)--(c) and \method on Self Forcing, Causal Forcing, and TaoMate-H3, and \cref{fig:supp_flash_sf,fig:supp_flash_cf,fig:supp_flash_h3} compare \method with its accelerated variants.
An action switch leaves the visual cache unchanged (\cref{sec:swap}), so the ablation and acceleration figures show only subject, appearance, and background switches.
In every figure, all rows are sampled at the same time stamps, three per prompt segment at a constant interval; SF and CF denote Self Forcing and Causal Forcing, and Ablations (a)--(c) are defined in \cref{sec:setup}.

\clearpage

\section{Implementation Details}
\label{sec:supp_method_details}

On the Wan-based generators, Temporal Anchor Tethering uses a gap of $G=12$ latents with $S=3$ anchor, $L=15$ local, and $C=3$ current latents; on TaoMate-H3, it uses $G=40$ latents with the 12 anchor latents and the two most recent clean commits as local history.
Regional Anchor Reconstruction follows the native sampler of each generator: the four-step schedule of Self Forcing and Causal Forcing and the three-step schedule of TaoMate-H3.
Localization uses Grounding DINO with a Swin-T backbone and SAM~2.1 with the Hiera-Tiny backbone on all generators.

\section{User Study Ethics}
\label{sec:supp_user_ethics}

In the user study (\cref{sec:user}), participants took part voluntarily and answered anonymously; they only watched videos generated by the evaluated methods from the prompts of \bench and chose the method they preferred for each question.
The videos contain no harmful or sensitive content, the task involves no intervention beyond viewing and answering, and the anonymous answers are used only in aggregate as vote counts.
The study therefore poses no foreseeable risk to the participants and did not require specific ethics approval.

\end{document}